\ifdefined\pdftexversion\pdfoutput=1\fi
\documentclass[10pt,twocolumn,letterpaper]{article}

\usepackage[pagenumbers]{iccv}

\usepackage{iftex}
\ifXeTeX
  \usepackage[no-math]{fontspec}
\fi
\usepackage{microtype}
\usepackage{graphicx}
\usepackage{booktabs}
\usepackage{amsmath,amssymb,amsfonts,amsthm}
\usepackage{bm}
\usepackage{mathtools}
\usepackage{multirow}
\usepackage{enumitem}
\usepackage{xspace}
\usepackage{xcolor}
\usepackage[pagebackref,breaklinks,colorlinks,allcolors=MidnightBlue]{hyperref}
\usepackage{xr}

\newcommand{\AccConvFree}{36}
\newcommand{\AccConvQuarter}{14}
\newcommand{\AccConvTen}{7}
\newcommand{\CostFracQuarter}{11}
\newcommand{\CostFracTen}{2}

\newcommand{\GainFracQuarter}{23}
\newcommand{\GainFracTen}{12}
\newcommand{\GainFree}{0.65}

\newcommand{\MEDDISPtwodgs}{3.8}
\newcommand{\MESHFree}{0.780}

\newcommand{\MESHLock}{0.641}

\newcommand{\MESHmonoCount}{3}
\newcommand{\MESHtwodgs}{1.193}

\newcommand{\MedDispFree}{0.92}
\newcommand{\MedDispTenMax}{0.098}
\newcommand{\MedDispTenMin}{0.093}
\newcommand{\MedianAnchorAcc}{0.250}
\newcommand{\MeshLockBeatsFreeCount}{6}
\newcommand{\MeshLockBestCount}{5}
\newcommand{\MeshRelIncFree}{22}

\newcommand{\MeshRelRedLock}{17.8}
\newcommand{\MeshRelRedLockEx}{17.0}
\newcommand{\PSNRFree}{27.31}
\newcommand{\PSNRFreeEx}{27.19}
\newcommand{\PSNRLock}{26.66}
\newcommand{\PSNRLockEx}{26.49}

\newcommand{\PSNRgainMax}{1.34}
\newcommand{\PSNRgainMaxScan}{63}
\newcommand{\PSNRgainMin}{0.21}
\newcommand{\PSNRgainMinScan}{37}
\newcommand{\PSNRmonoCount}{7}

\newcommand{\SUPFree}{0.562}
\newcommand{\SUPFreeEx}{0.571}
\newcommand{\SUPLock}{0.322}
\newcommand{\SUPLockEx}{0.329}

\newcommand{\SUPmonoCount}{7}

\newcommand{\SpearmanRefBenefit}{0.71}
\newcommand{\SupAccIncFree}{0.387}
\newcommand{\SupCompIncFree}{0.094}
\newcommand{\SupRelIncFree}{75}
\newcommand{\WorstAnchorAcc}{0.429}
\newcommand{\WorstAnchorScan}{63}



\newcommand{\R}{\mathbb{R}}

\newcommand{\cB}{\mathcal{B}}
\newcommand{\cC}{\mathcal{C}}

\newcommand{\cK}{\mathcal{K}}
\newcommand{\cL}{\mathcal{L}}

\theoremstyle{plain}
\newtheorem{theorem}{Theorem}
\newtheorem{proposition}[theorem]{Proposition}
\newtheorem{corollary}[theorem]{Corollary}
\newtheorem{lemma}[theorem]{Lemma}
\theoremstyle{remark}
\newtheorem{remark}[theorem]{Remark}

\title{GaugeLock-GS: Certifying and Pricing Geometric Tolerances\\in Gaussian Splatting}

\author{Fariborz Taherkhani\thanks{Work done while at Carnegie Mellon University.}\\[6pt]
  {\small\href{https://github.com/Ulteraa/GaugeLock-GS}{\texttt{https://github.com/Ulteraa/GaugeLock-GS}}}}
\hypersetup{pdftitle={GaugeLock-GS: Certifying and Pricing Geometric Tolerances in Gaussian Splatting},
  pdfauthor={Fariborz Taherkhani}}
\begin{document}
\maketitle
\raggedbottom
\begin{abstract}
Gaussian splatting is increasingly fitted on top of geometry measured independently by multi-view stereo, LiDAR or survey, yet photometric optimization improves images partly by silently moving that geometry. We study \emph{hard geometric tolerances}: every surfel keeps a persistent anchor, and after each update its center offset is projected exactly onto a prescribed set, so one radius $\rho$ spans exact locking, bounded refinement and unconstrained fitting. We analyze what such a contract certifies and what it costs. With frozen surfel normals, every rendered median-depth point lies within $\rho$ of the tangent plane of the anchor that produced it; this yields an error budget for rendered surfaces in which motion along the surface matters only through normal error and curvature. In a smooth idealization, per-anchor gradient norms are the first-order shadow prices of the tolerance, and every minimizer of a quadratic penalty also solves an aggregate RMS-budget problem, so soft control bounds typical motion but not the worst case. A controlled 40k-step study on seven DTU scenes measures this trade-off. Unconstrained centers gain \GainFree~dB held-out PSNR over exact locking but raise center-support error by \SupRelIncFree\% and common-extractor mesh error by \MeshRelIncFree\%. A 0.10\,mm tolerance buys \GainFracTen\% of that PSNR gain for \CostFracTen\% of the support cost, whereas soft penalties matched in median motion displace some centers by 17--21\,mm. Locking's surface advantage shrinks as the reference degrades: the only scene where free centers give a better mesh has the least accurate anchors.
\end{abstract}

\section{Introduction}
Gaussian splatting~\cite{kerbl2023gaussian,huang20242dgs} is increasingly fitted on top of geometry that was measured independently, by multi-view stereo (MVS)~\cite{schonberger2016mvs,jiang2025monomvs}, LiDAR or survey. In mapping, inspection and digital-twin pipelines that geometry is the reference, and the rendered model is expected to inherit it. Photometric optimization does not respect this division of labor. It lowers the image loss by changing color, opacity and shape, but also by moving primitive centers, and the resulting drift is invisible in image metrics. In our experiments unconstrained centers move a median of \MedDispFree\,mm away from accurate MVS anchors to gain \GainFree\,dB of held-out PSNR.

\begin{figure*}[!t]
    \centering
    \includegraphics[width=\textwidth]{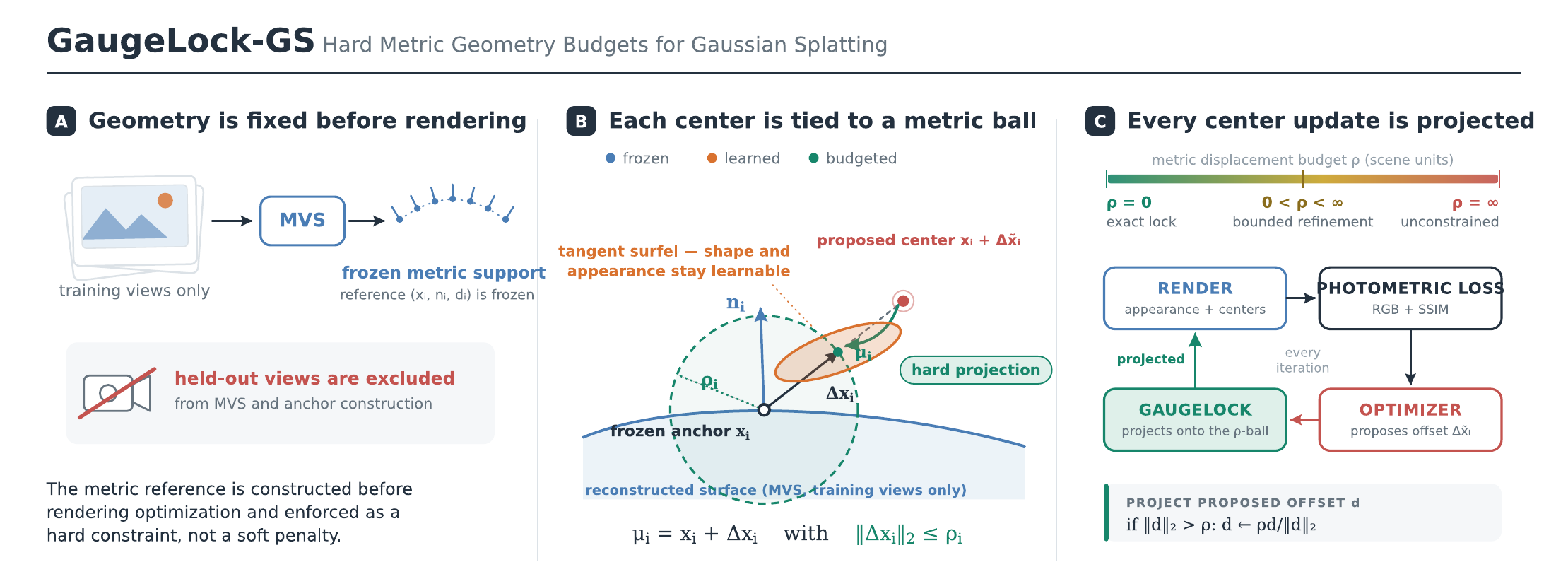}
    \caption{\textbf{GaugeLock-GS.}
    (A) Training-view MVS builds a frozen metric reference; held-out views enter neither MVS nor anchors.
    (B) Each tangent surfel learns appearance and shape, while its center is tied to anchor $\bm x_i$ by a hard contract, here $\|\Delta\bm x_i\|_2\le\rho$.
    (C) After every update the optimizer proposal $\widetilde{\Delta\bm x}_i$ is projected exactly onto the feasible set. One global $\rho$ spans exact locking, bounded refinement and free centers.}
\label{fig:method}
\end{figure*}

We ask what a \emph{hard} geometric tolerance certifies and what it costs. GaugeLock-GS attaches every tangent surfel to a persistent anchor $\bm x_i$ and, after every optimizer update, projects its center offset onto a prescribed convex set,
\begin{equation}
 \bm\mu_i=\bm x_i+\Delta\bm x_i,\qquad \Delta\bm x_i\in\cC_i,\qquad\text{\eg}\ \ \cC_i=\{\|\Delta\bm x_i\|_2\le\rho\}.
 \label{eq:intro_contract}
\end{equation}
A single radius spans exact locking ($\rho=0$), bounded refinement and unconstrained fitting ($\rho=\infty$). Anchors, bounded offsets, frozen positions and Euclidean projection are not new in themselves~\cite{lu2024scaffold,guedon2024frosting,zhang2026anchorsplat,kwak2026geometrypreserving,jung2026tlccalib,parikh2014proximal}. What has been missing is an account of what such a contract guarantees beyond the centers, what it costs in image quality, and how it differs from the soft penalties that are commonly used instead.

We provide that account. \emph{Certification:} with frozen surfel normals, every rendered median-depth point lies within $\rho$ of the tangent plane of the anchor that produced it (Thm.~\ref{thm:plane}). This lifts the center bound to rendered geometry and yields an error budget in which motion \emph{within} the tangent plane, which leaves that plane unchanged, matters only through normal error and curvature (Cor.~\ref{cor:budget}). \emph{Pricing:} for a smooth, nondegenerate idealization of the loss, the per-anchor gradient norm is the first-order shadow price of the tolerance (Prop.~\ref{prop:price}); and every minimizer of a quadratic penalty also minimizes the loss under its own aggregate RMS budget, so soft control bounds typical motion but not the worst case (Prop.~\ref{prop:soft}).

A controlled study on seven DTU scenes~\cite{jensen2014dtu} changes only the radius in one implementation and measures four quantities separately: offsets, ground-truth center support, held-out images and meshes from a common extractor. Held-out PSNR and support error both increase with $\rho$ on all seven scenes. Small tolerances are disproportionately efficient: $\rho=0.10$\,mm buys \GainFracTen\% of the unlocking PSNR gain for \CostFracTen\% of its support cost. Locking lowers mean mesh error by \MeshRelRedLock\%, and its advantage shrinks as the reference degrades. Soft penalties matched in median motion displace some centers by 17--21\,mm.

\noindent Our contributions are:
\begin{itemize}[leftmargin=*,itemsep=1pt,topsep=2pt]
\item GaugeLock, a hard, metric, reference-relative tolerance for persistent Gaussian centers, enforced by exact projection for any optimizer.
\item A chain of worst-case containment bounds from centers to rendered depth and depth-fused meshes, with a rendered-surface error budget that separates provider error, tolerance, normal error and footprint, and that singles out normal motion as the geometrically relevant component.
\item A pricing analysis: first-order shadow prices of the tolerance, their use for allocating it, and an exact statement of what soft quadratic penalties control.
\item A controlled seven-scene study, with seed, penalty and scene-scale controls, that measures the price of preservation, exhibits the soft-control tails, and shows when locking stops paying off.
\end{itemize}

\section{Related Work}
\paragraph{Surface-oriented Gaussian splatting.}
Surface splatting renders filtered point primitives~\cite{zwicker2001surface}; NeRF and 3DGS fit neural fields and explicit Gaussians by differentiable rendering~\cite{mildenhall2020nerf,kerbl2023gaussian}, and Mip-Splatting band-limits Gaussians against aliasing~\cite{yu2024mipsplatting}. 2DGS and Gaussian Surfels replace volumetric Gaussians by oriented disks with ray--plane depth~\cite{huang20242dgs,dai2024surfels}; SuGaR, PGSR, RaDe-GS and Gaussian Opacity Fields improve mesh extraction, planar depth or rendered depth~\cite{guedon2024sugar,chen2024pgsr,zhang2026radegs,yu2024gof}; 3DGSR and GSDF couple splats with implicit surfaces~\cite{lyu20243dgsr,yu2024gsdf}. DN-Splatter, GausSurf and GSPrior inject depth, normal, MVS or TSDF priors~\cite{turkulainen2025dnsplatter,wang2024gaussurf,noda2026self}, and stochastic-solid grounding separates reconstruction from rendering~\cite{zhang2026geometrygrounded}; Quadratic GS, VCR-GauS and the sparse-voxel GeoSVR further raise DTU accuracy~\cite{zhang2025qgs,chen2024vcrgaus,li2025geosvr}. These methods aim to \emph{improve} inferred geometry; we ask what is certified and lost when a designated external reference may move only within a stated tolerance. Analysis of when 3DGS recovers real surfaces~\cite{wang2026surfaces} is complementary: it characterizes ambiguity, whereas we bound motion relative to a reference.

\paragraph{Geometric priors as soft guidance.}
DS-NeRF, dense depth priors, RegNeRF and SparseNeRF regularize depth with sparse, completed, unseen-view or ranking cues~\cite{deng2022dsnerf,roessle2022densepriors,niemeyer2022regnerf,wang2023sparsenerf}; NeuS, VolSDF, Neuralangelo and MonoSDF recover signed-distance surfaces~\cite{wang2021neus,yariv2021volsdf,li2023neuralangelo,yu2022monosdf}. Point-NeRF grows and prunes neural points initialized by MVS~\cite{xu2022pointnerf}; MVSGaussian, MVPGS, Sparse2DGS and multiview geometric regularization initialize or supervise Gaussians with MVS geometry~\cite{liu2024mvsgaussian,xu2024mvpgs,wu2025sparse2dgs,kim2025mvgeoreg}. Priors enter as penalties whose effect depends on loss scale. Proposition~\ref{prop:soft} makes the consequence precise: a quadratic penalty bounds aggregate, not pointwise, motion.

\paragraph{Anchors, bounded offsets and fixed support.}
Scaffold-GS and SOGS organize Gaussians around anchors with learned offsets~\cite{lu2024scaffold,zhang2025sogs}, and GARD-GS distills point clouds into Gaussians under anchor regularization~\cite{zhang2026gard}. AnchorSplat predicts bounded anchor-relative Gaussians feed-forward~\cite{zhang2026anchorsplat}, and a different AnchorSplat enhances Gaussian assets with $\epsilon\tanh(\cdot)$ offsets, a box with $\ell_2$ ceiling $\sqrt3\epsilon$~\cite{zhu2026anchorsplat}. Gaussian Frosting confines centers to prismatic cells around an extracted mesh~\cite{guedon2024frosting}, GaMeS and Mani-GS bind Gaussians to mesh faces~\cite{waczynska2024games,gao2025manigs}, PAGaS and SGAD-SLAM move Gaussians only along pixel rays~\cite{pagas2026,hu2026sgad}, and Point-SLAM keeps existing support points fixed while optimizing features~\cite{sandstrom2023pointslam}; SplaTAM grows and updates a Gaussian map~\cite{keetha2024splatam}. Exact locking also appears as an engineering device: LiDAR--camera calibration blocks photometric gradients from Gaussian positions or freezes reliable LiDAR points as anchor Gaussians~\cite{kwak2026geometrypreserving,jung2026tlccalib}, and LiDAR-anchored reconstruction fixes anchor centers to keep the measured reference~\cite{yi2026lidaranchored}. Hard confinement, fixed support and our $\rho=0$ case therefore exist. Table~\ref{tab:priorcontrols} contrasts their reference objects. To our knowledge, none of them studies intermediate tolerances or analyzes what a center constraint implies for rendered depth and what it costs, which is our focus.

\paragraph{Constrained optimization and sensitivity.}
Euclidean projection onto convex sets is standard~\cite{parikh2014proximal,boyd2004convex}, and constrained Gaussian fitting from coarse poses and noisy LiDAR restricts per-group parameter search spaces~\cite{peng2025constrained}. Our pricing results instantiate classical sensitivity analysis: Lagrange multipliers as derivatives of the optimal value~\cite{fiacco1983introduction,bonnans2000perturbation} and Everett's correspondence between penalized and budget-constrained problems~\cite{everett1963generalized}. The certification results rest on the regularity of distance functions to sets of positive reach~\cite{federer1959curvature,gilbarg2001elliptic}.

\paragraph{Geometry providers and evaluation.}
SfM/MVS~\cite{schonberger2016sfm,schonberger2016mvs}, MVSNet~\cite{yao2018mvsnet} and MonoMVSNet~\cite{jiang2025monomvs} supply references; we use MonoMVSNet without claiming provider independence. DTU~\cite{jensen2014dtu} supports controlled object-scale evaluation; Tanks and Temples and Mip-NeRF~360~\cite{knapitsch2017tanks,barron2022mipnerf360} test scene scale. TSDF fusion and screened Poisson~\cite{curless1996volumetric,kazhdan2013screened} add surface-estimation choices, so we evaluate centers and common-extractor meshes separately.

\begin{table}[t]
\centering
\caption{\textbf{Reference objects and position controls} (mechanisms, not an experimental ranking).}
\label{tab:priorcontrols}
\footnotesize
\setlength{\tabcolsep}{3pt}
\renewcommand{\arraystretch}{1.08}
\begin{tabular}{@{}p{0.27\columnwidth}p{0.69\columnwidth}@{}}
\toprule
Method & Reference; position control \\
\midrule
Frosting~\cite{guedon2024frosting} & extracted mesh layer; centers in prismatic cells \\
Point-SLAM~\cite{sandstrom2023pointslam} & RGB-D point map; existing support fixed \\
LiDAR calibration~\cite{kwak2026geometrypreserving,jung2026tlccalib} & LiDAR points; positions frozen ($\rho=0$) \\
AnchorSplat~\cite{zhang2026anchorsplat} & prior anchors; bounded predicted residuals \\
AnchorSplat~\cite{zhu2026anchorsplat} & existing Gaussians; coordinate-wise $\epsilon\tanh$ box \\
GSPrior~\cite{noda2026self} & evolving TSDF; surface-directed projection \\
PAGaS, SGAD~\cite{pagas2026,hu2026sgad} & pixel rays; one depth degree of freedom \\
\textbf{GaugeLock-GS} & persistent MVS anchors; projected metric set, certified to rendered depth \\
\bottomrule
\end{tabular}
\end{table}

\section{Method}
\label{sec:method}

\subsection{Anchored tangent surfels}
Before Gaussian optimization, an independent reconstruction from the training views produces $N$ anchors $(\bm x_i,\bm n_i,d_i)$: positions, unit normals and local spacings, all immutable. Each anchor carries one tangent surfel~\cite{huang20242dgs} with center $\bm\mu_i=\bm x_i+\Delta\bm x_i$, opacity $\alpha_i=\sigma(o_i)$, degree-1 spherical-harmonic color, and in-plane covariance
\begin{equation}
 \Lambda_i=Q(\phi_i)\operatorname{diag}\!\big(d_i^2e^{2\bar g_{i1}},d_i^2e^{2\bar g_{i2}}\big)Q(\phi_i)^{\!\top},
 \label{eq:cov}
\end{equation}
where $\bar g_{ij}=\operatorname{clip}(g_{ij},-c,c)$ with $c=1.5$, so every tangent scale is at most $\sigma_i^{\max}=e^{c}d_i$. The surfel plane keeps the anchor normal $\bm n_i$; only the in-plane angle $\phi_i$ is learned. Rendering uses the unmodified 2DGS rasterizer. With $P_i=I-\bm n_i\bm n_i^\top$ we split an offset into normal and tangential parts, $\Delta\bm x_i=a_i\bm n_i+P_i\Delta\bm x_i$, $a_i=\bm n_i^\top\Delta\bm x_i$.

\subsection{Hard tolerance contracts}
Let $\cC_i\subset\R^3$ be closed, convex and contain $\bm 0$. After every optimizer step that proposes $\widetilde{\Delta\bm x}_i$ (SGD, Adam or any other update), GaugeLock sets
\begin{equation}
 \Delta\bm x_i\leftarrow\Pi_{\cC_i}\big(\widetilde{\Delta\bm x}_i\big)=\operatorname*{arg\,min}_{\bm d\in\cC_i}\big\|\bm d-\widetilde{\Delta\bm x}_i\big\|_2 .
 \label{eq:projection}
\end{equation}
Feasibility then holds at every step for every proposal, independently of loss scale, learning rate and schedule. The main experiments use the ball $\cB_\rho=\{\|\bm d\|_2\le\rho\}$, whose projection rescales exterior proposals to norm $\rho$; $\rho=0$ fixes the center and $\rho=\infty$ is the identity. The cylinder $\cK_i(\rho_\perp,\rho_\parallel)=\{\bm d:|\bm n_i^\top\bm d|\le\rho_\perp,\ \|P_i\bm d\|_2\le\rho_\parallel\}$ is a product of sets in orthogonal coordinates, so its projection is separable: clip $a_i$ to $[-\rho_\perp,\rho_\perp]$ and radially shrink $P_i\Delta\bm x_i$ (Lemma~\ref{lem:cylinder}). With persistent one-to-one identities the centers $X=\{\bm\mu_i\}$ and anchor positions $X_0=\{\bm x_i\}$ obey $d_H(X,X_0)\le\rho_{\max}:=\max_i\max_{\bm d\in\cC_i}\|\bm d\|$; if $d_H(X_0,S)\le\bar\delta$ for a surface $S$, then $d_H(X,S)\le\bar\delta+\rho_{\max}$. The tolerance is relative: it neither estimates nor removes provider error. Radii are metric, so a similarity with scale factor $s$ maps $\rho$ to $s\rho$.

\subsection{What a tolerance certifies}
\label{sec:certify}
A center bound alone says nothing about what is rendered: a surfel has spatial extent, and opacity decides which primitive is seen. The structure of surfel rendering nevertheless transfers the contract to rendered depth. The 2DGS rasterizer intersects each pixel ray with the plane of every overlapping surfel and admits a contribution only if $\alpha_j\exp(-\tfrac12\|\bm s\|^2)\ge1/255$ at the intersection's local coordinates $\bm s$ (object-space kernel) or a screen-space low-pass counterpart passes. Its median depth is the intersection depth of the last admitted surfel reached while transmittance still exceeds one half.

\begin{figure}[t]
\centering
\includegraphics[width=\columnwidth]{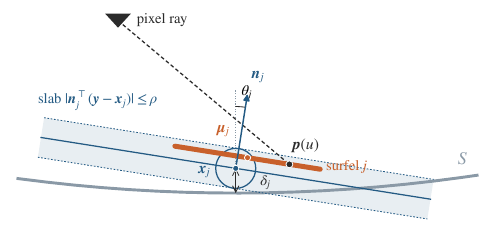}
\caption{\textbf{What a tolerance certifies} (cross-section). Surfel $j$ keeps the anchor normal $\bm n_j$, so the rendered median-depth point $\bm p(u)$ lies on a plane parallel to the anchor tangent plane, inside the slab of half-width $\rho$ (Thm.~\ref{thm:plane}). Its distance to the true surface $S$ is bounded by provider error $\delta_j$, normal offset, normal error $\theta_j$ times in-plane extent, and curvature (Cor.~\ref{cor:budget}). Sliding $\bm\mu_j$ within its plane leaves the plane unchanged.}
\label{fig:certificate}
\end{figure}

\begin{theorem}[Plane confinement of rendered depth]
\label{thm:plane}
Let $\bm p(u)$ be the median-depth point on the rasterizer's ray through pixel $u$, produced by surfel $j$. Then
\begin{equation}
 \bm n_j^\top\big(\bm p(u)-\bm x_j\big)=\bm n_j^\top\Delta\bm x_j ,
 \label{eq:plane}
\end{equation}
so $\bm p(u)$ lies within $\rho_\perp^{(j)}=\max_{\bm d\in\cC_j}|\bm n_j^\top\bm d|$ ($=\rho$ for the ball) of anchor $j$'s tangent plane. If also $\alpha_je^{-\|\bm s\|^2/2}\ge1/255$ (object-space admission), then $\|\bm p(u)-\bm\mu_j\|\le r_j:=\kappa_j\sigma_j^{\max}$ with $\kappa_j=\sqrt{2\ln(255\,\alpha_j)}<3.33$.
\end{theorem}

Under exact locking the rendered depth map is therefore a patchwork of pieces of anchor tangent planes (Fig.~\ref{fig:certificate}), each within $r_j$ of its center wherever the object-space kernel admits it: optimization chooses which piece is seen, through opacity and shape, but cannot move it off its anchor plane. Equation~\eqref{eq:plane} also shows that only normal motion moves rendered geometry off the reference planes. Tangential motion leaves the supporting plane unchanged, although it still changes the loss, coverage and which surfel is seen. The next result makes this precise relative to the true surface.

\begin{corollary}[Rendered-surface error budget]
\label{cor:budget}
Let $S$ be a closed $C^2$ surface with reach $R$ (a local version for surface patches is in Supp.~\ref{app:proofs}), $\delta_j=d(\bm x_j,S)$, and $\theta_j$ the angle between $\bm n_j$ and the normal line of $S$ at the point nearest $\bm x_j$. Let $\bm p$ lie on surfel $j$'s plane with $\|\bm p-\bm\mu_j\|\le r$; by Theorem~\ref{thm:plane}, $\bm p=\bm p(u)$ and $r=r_j$ qualify under the object-space kernel. If the segment from $\bm x_j$ to $\bm p$ lies within distance $t<R$ of $S$, then
\begin{equation}
 d(\bm p,S)\le\delta_j+|a_j|\cos\theta_j+\big(\|P_j\Delta\bm x_j\|+r\big)\sin\theta_j+\frac{(\|\Delta\bm x_j\|+r)^2}{2(R-t)} .
 \label{eq:budget}
\end{equation}
With $r=0$ the bound holds for the center $\bm\mu_j$.
\end{corollary}

The four terms separate provider error, permitted normal motion, normal error times footprint, and curvature times footprint squared. Because $r_j$ can reach $\sqrt{2\ln255}\,e^{c}d_j\approx14.9\,d_j$, the footprint terms dominate for rendered points: the budget bounds containment rather than estimating accuracy, and it is tightest for centers ($r=0$). Two consequences follow. Displacement along the surface should cost little accuracy when anchor normals are good. And since distance is 1-Lipschitz, motion lowers a center's error below $\delta_j$ by at most $\min(\delta_j,\|\Delta\bm x_j\|)$, so freeing centers can pay off only where the reference is poor. Fusing such depths with a truncated signed distance function (TSDF) keeps every mesh vertex within one truncation distance, one voxel and one pixel's footprint of a rendered point, a worst-case \emph{containment} bound for the extracted mesh (Cor.~\ref{cor:containment}); it limits where surface can appear, not how accurate it is.

\subsection{What a tolerance costs}
\label{sec:cost}
Let $\cL(\Delta\bm X,\bm\omega)$ be the training loss and $\bm\omega$ all non-center parameters. Larger radii can only lower the optimal loss; the question is by how much.

\begin{proposition}[Shadow prices of the tolerance]
\label{prop:price}
Let $\cL$ be $C^2$ near $(\bm 0,\bm\omega^\star)$, where $\bm\omega^\star$ is a local minimizer at exact lock with $\nabla^2_{\bm\omega\bm\omega}\cL(\bm 0,\bm\omega^\star)\succ0$; let $\cL^\star(\bm\rho)$ be the minimum of $\cL$ over feasible points of a fixed neighborhood of $(\bm 0,\bm\omega^\star)$, and $\pi_i=\|\nabla_{\Delta\bm x_i}\cL(\bm 0,\bm\omega^\star)\|_2$. For radii $\bm\rho=\epsilon\bm e$ with $\bm e\ge\bm 0$,
\begin{equation}
 \cL^\star(\epsilon\bm e)=\cL^\star(\bm 0)-\epsilon\textstyle\sum_i e_i\pi_i+O(\epsilon^2\|\bm e\|^2).
 \label{eq:price}
\end{equation}
If all $\rho_i>0$ and the solution satisfies second-order sufficiency and strict complementarity, $\partial\cL^\star/\partial\rho_i$ equals $-\|\nabla_{\Delta\bm x_i}\cL\|_2$ at that solution if anchor $i$'s constraint is active, and $0$ otherwise.
\end{proposition}

The \emph{pressure} $\pi_i$ is the first-order value of freeing anchor $i$, computable from a locked checkpoint with one gradient-accumulating pass over the training views. To first order, the best allocation of a total budget $\sum_i\rho_i=N\bar\rho$ with caps $\rho_i\le\rho_{\max}$ grants $\rho_{\max}$ to the highest-pressure anchors (Cor.~\ref{cor:allocation}). We expect high pressure to flag anchors whose images disagree with the reference, because the anchor is wrong or appearance capacity is insufficient.

\begin{proposition}[What a quadratic penalty controls]
\label{prop:soft}
(i) A (local) minimizer of $\cL+\frac{\lambda}{N}\sum_i\|\Delta\bm x_i\|^2$ is a (local) minimizer of $\cL$ under the aggregate budget $\frac1N\sum_i\|\Delta\bm x_i\|^2\le r_\lambda^2$, where $r_\lambda$ is its own RMS displacement. (ii) That budget admits a single displacement of $\sqrt N r_\lambda$, and at stationarity $\Delta\bm x_i=-\frac{N}{2\lambda}\nabla_{\Delta\bm x_i}\cL$: motion is proportional to the local gradient and unbounded in it. (iii) At a KKT point of the ball contract every anchor with $\nabla_{\Delta\bm x_i}\cL\ne\bm 0$ is active and satisfies $\Delta\bm x_i=-\rho\,\nabla_{\Delta\bm x_i}\cL/\|\nabla_{\Delta\bm x_i}\cL\|$: the response saturates.
\end{proposition}

At such a point the ball acts as a per-anchor penalty $\frac{\lambda_i}2\|\Delta\bm x_i\|^2$ with weight $\lambda_i=\|\nabla_{\Delta\bm x_i}\cL\|/\rho$ adapted to the anchor ($\|\nabla_{\Delta\bm x_i}\cL\|\to\pi_i$ as $\rho\to0$), whereas one global $\lambda$ cannot bound the worst case without knowing the largest pressure. In a linear-quadratic model soft displacements are rescaled pressures (Prop.~\ref{prop:softcounterexample}), so soft control matched in median motion should leave a displacement tail as heavy as the pressure tail. Propositions~\ref{prop:price} and~\ref{prop:soft} describe constrained optima, not finite projected-Adam iterates. Proofs of all statements are in Supp.~\ref{app:proofs}.

\subsection{Preserved foreground and free background}
At scene scale we render, at every iteration, the union $U=A\cup B$ of the anchored population $A$ and a free background $B$ that may move, clone, split and prune. The contract still gives $d_H(A,X_0)\le\rho$ and $\sup_{\bm x\in X_0}d(\bm x,U)\le\rho$, with $X_0\subseteq U$ under exact locking, but it bounds nothing about $B$ (Prop.~\ref{prop:mixedpopulation}).

\subsection{Objective and implementation}
We minimize $\cL=0.8\operatorname{mean}|\widehat I-I|+0.2(1-\mathrm{SSIM}(\widehat I,I))+10^{-5}R_g$~\cite{wang2004ssim} on mask-composited RGB, where $R_g$ is the mean squared \emph{unclipped} log-scale over the sampled view's anchors; the alpha-loss weight is zero (Supp.~\ref{sec:alpha}). There is no densification or pruning. Learning rates for appearance, opacity, scale, angle and offsets are $0.01$, $0.01$, $0.002$, $0.002$ and $0.004$. A visibility cache built from the initial anchors with an 8\% frustum margin is shared by all radii; mesh extraction queries moved centers.

\section{Experimental Protocol}
\label{sec:protocol}
\paragraph{Data and split.}
We use DTU scans $\{24,37,40,55,63,65,69\}$~\cite{jensen2014dtu} at $576\times416$ and hold out views $\{0,8,16,24,32,40,48\}$ of each 49-view scene. MonoMVSNet~\cite{jiang2025monomvs} uses only the remaining 42 views, as references and sources. Fused clouds are voxelized at 0.4\,mm, leaving 0.85--2.40M anchors per scene, hashed and shared by all branches. Scan24 served for development; the other six test the frozen recipe.

\paragraph{Matched radius sweep.}
Each scene is trained from scratch for 40k steps at $\rho\in\{0,0.10,0.25,\infty\}$\,mm with seed~1, changing nothing else; the same-code $\rho=\infty$ branch is the causal comparator. Official 2DGS~\cite{huang20242dgs} (commit \texttt{335ad612}) with the same anchors, SH1 and no densification, but its own losses, free orientation, seed~0 and 30k steps, is an external reference only.

\paragraph{Four measurements.}
We report (i) offset statistics, (ii) DTU accuracy and completeness of the center set (\emph{support}), (iii) held-out PSNR/SSIM, and (iv) DTU error of meshes from one common extractor, all with the official evaluator (observation masks, ground-plane filtering, fixed randomness). The overall score averages accuracy and completeness; scene means weight scenes equally. The extractor fuses masked median depth from the 42 training cameras with Open3D TSDF (voxel $1/1024$ of twice the camera focus radius, truncation five voxels, no alpha gate) and keeps the 50 largest components, a rule fixed before scoring.

\paragraph{Controls.}
Scans 24, 37 and 63 are repeated with three seeds at $\rho\in\{0,0.10,\infty\}$ (27 endpoints); 37 and 63 were chosen as the non-development scenes with the highest locked support error. For the soft control we remove projection and add $\frac{\lambda_c}{N}\sum_i\|\Delta\bm x_i\|_2^2$. A Scan24 sweep over $\lambda_c\in\{10^{-3},\dots,10\}$ selects the value whose final median displacement is nearest the hard target, using no image or ground-truth score; $\lambda_c=0.01$ is transferred unchanged to scans 37 and 63.

\begin{table*}[!t]
\centering
\caption{\textbf{Matched radius sweep on seven DTU scenes.} Held-out PSNR (dB)\,$\uparrow$, center-support error (mm)\,$\downarrow$ and common-extractor mesh error (mm)\,$\downarrow$. Within a scene all branches share anchors, split, initialization, renderer, optimizer and 40k steps; only $\rho$ changes. Bold marks the best value per scene and metric. PSNR increases with $\rho$ on \PSNRmonoCount/7 scenes and support error on \SUPmonoCount/7. Full-precision values: Supp.~Tables~\ref{tab:frontierfull} and~\ref{tab:commonmeshfull}.}
\label{tab:main}
\footnotesize
\setlength{\tabcolsep}{3.6pt}
\begin{tabular}{@{}l ccc ccc ccc ccc@{}}
\toprule
& \multicolumn{3}{c}{$\rho=0$ (lock)} & \multicolumn{3}{c}{$\rho=0.10$\,mm} & \multicolumn{3}{c}{$\rho=0.25$\,mm} & \multicolumn{3}{c}{$\rho=\infty$ (free)}\\
\cmidrule(lr){2-4}\cmidrule(lr){5-7}\cmidrule(lr){8-10}\cmidrule(l){11-13}
Scan & PSNR & Supp. & Mesh & PSNR & Supp. & Mesh & PSNR & Supp. & Mesh & PSNR & Supp. & Mesh\\
\midrule
24 & 27.67 & \textbf{0.279} & \textbf{0.486} & 27.76 & 0.284 & 0.503 & 27.80 & 0.306 & 0.499 & \textbf{28.03} & 0.511 & 0.633 \\
37 & 26.77 & \textbf{0.409} & \textbf{0.843} & 26.85 & 0.412 & 0.851 & 26.85 & 0.426 & 0.847 & \textbf{26.98} & 0.575 & 0.902 \\
40 & 27.64 & \textbf{0.276} & 0.430 & 27.74 & 0.281 & \textbf{0.429} & 27.83 & 0.300 & \textbf{0.429} & \textbf{28.22} & 0.478 & 0.495 \\
55 & 26.42 & \textbf{0.276} & \textbf{0.394} & 26.51 & 0.284 & 0.398 & 26.64 & 0.311 & 0.408 & \textbf{27.46} & 0.569 & 0.551 \\
63 & 28.30 & \textbf{0.378} & 0.924 & 28.45 & 0.382 & 0.927 & 28.57 & 0.402 & 0.925 & \textbf{29.65} & 0.616 & \textbf{0.906} \\
65 & 27.05 & \textbf{0.364} & \textbf{0.894} & 27.07 & 0.369 & 0.951 & 27.12 & 0.392 & 0.964 & \textbf{27.42} & 0.626 & 1.255 \\
69 & 22.73 & \textbf{0.272} & \textbf{0.517} & 22.78 & 0.278 & 0.525 & 22.83 & 0.300 & 0.535 & \textbf{23.41} & 0.562 & 0.714 \\
\midrule
Mean & 26.66 & \textbf{0.322} & \textbf{0.641} & 26.74 & 0.327 & 0.655 & 26.81 & 0.348 & 0.658 & \textbf{27.31} & 0.562 & 0.780 \\
Mean w/o 24 & 26.49 & \textbf{0.329} & \textbf{0.667} & 26.56 & 0.334 & 0.680 & 26.64 & 0.355 & 0.685 & \textbf{27.19} & 0.571 & 0.804 \\
 
\bottomrule
\end{tabular}
\end{table*}

\section{Results}
\label{sec:results}
\subsection{The price of preservation}
Table~\ref{tab:main} reports the matched sweep. Held-out PSNR and support error both increase with $\rho$ on every scene. On average, freeing the centers gains \GainFree\,dB (\PSNRLock$\to$\PSNRFree\,dB) and raises support error by \SupRelIncFree\% (\SUPLock$\to$\SUPFree\,mm). The per-scene gain ranges from \PSNRgainMin\,dB (Scan\PSNRgainMinScan) to \PSNRgainMax\,dB (Scan\PSNRgainMaxScan). Excluding the development scene leaves the pattern intact (\PSNRLockEx$\to$\PSNRFreeEx\,dB; \SUPLockEx$\to$\SUPFreeEx\,mm).

\begin{figure}[t]
\centering
\includegraphics[width=\columnwidth]{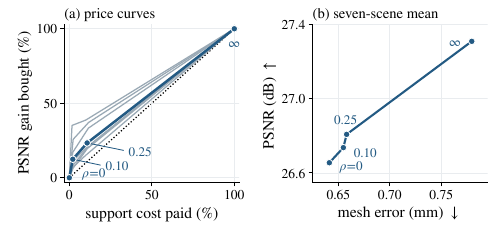}
\caption{\textbf{The price of preservation.} (a) Share of the unlocking PSNR gain bought versus share of the support cost paid, per scene (gray) and for the seven-scene means (blue), at $\rho=0,0.10,0.25$\,mm and $\infty$. Points above the diagonal buy appearance cheaply. (b) Mean held-out PSNR versus common-extractor mesh error. Only measured operating points are drawn.}
\label{fig:price}
\end{figure}

Small tolerances are disproportionately efficient (Fig.~\ref{fig:price}a). A 0.10\,mm tolerance buys \GainFracTen\% of the unlocking PSNR gain for \CostFracTen\% of its support cost, and 0.25\,mm buys \GainFracQuarter\% for \CostFracQuarter\%. All 14 finite-radius points lie above the diagonal, and the slope of the mean curve falls as $\rho$ grows. This is consistent with a nonzero first-order gain at the lock (Prop.~\ref{prop:price}), although Prop.~\ref{prop:price} concerns the training loss and the figure plots held-out PSNR.

Displacement converts poorly into accuracy loss. Freeing the centers raises support \emph{accuracy} error by \SupAccIncFree\,mm but completeness error by only \SupCompIncFree\,mm, and the accuracy loss equals \AccConvTen\%, \AccConvQuarter\% and \AccConvFree\% of the mean displacement at $\rho=0.10$, $0.25$ and $\infty$. This is consistent with Cor.~\ref{cor:budget}: motion within the tangent plane costs accuracy only through normal error and curvature.

\subsection{Surfaces follow the reference}
\label{sec:commonmesh}
Under the common extractor, locking gives the lowest mean mesh error: \MESHLock\,mm versus \MESHFree\,mm for free centers, \MeshRelRedLock\% lower (\MeshRelRedLockEx\% without Scan24). It beats free centers on \MeshLockBeatsFreeCount/7 scenes and is best among the four radii on \MeshLockBestCount/7, yet the full mesh ordering is monotone on only \MESHmonoCount/7 scenes: the center ordering does not transfer one-to-one to surfaces. Theorem~\ref{thm:plane} is consistent with the direction of the effect: locked surfels render depth only on anchor tangent planes, whereas free surfels may shift their planes by up to their displacement, a median of \MedDispFree\,mm.

\begin{figure*}[t]
\centering
\includegraphics[width=\textwidth]{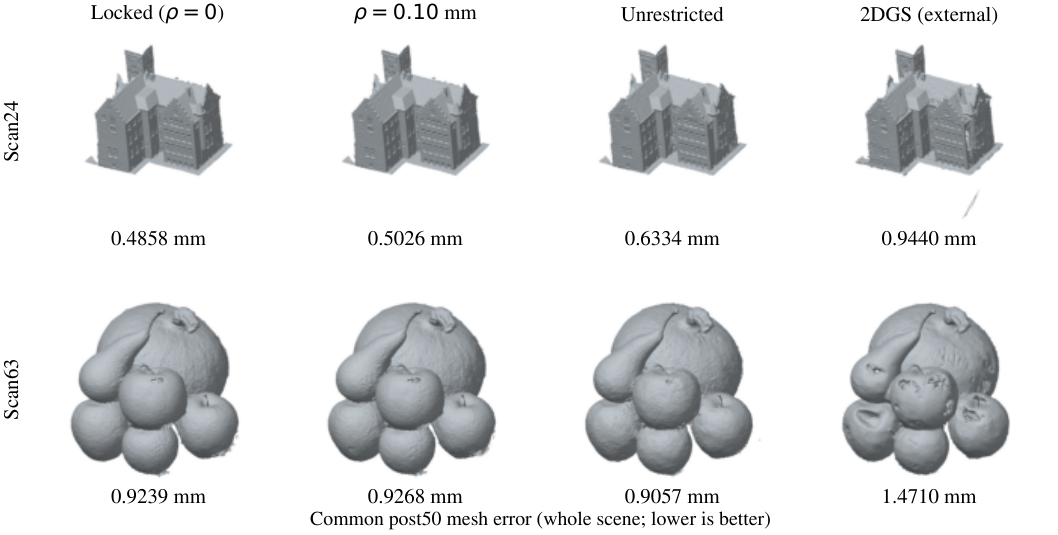}
\caption{\textbf{Evaluated surfaces from the common extractor} for Scan24 (top) and Scan63 (bottom): training-view median depth, identical TSDF settings and component rule, shared camera and lighting per row, no smoothing or hole filling. Values are whole-scene DTU mesh errors. The 2DGS column shares initialization and extraction but not training recipe. Scan63, whose anchors are the least accurate, is the scene where free centers win.}
\label{fig:meshes}
\end{figure*}

\begin{figure*}[t]
\centering
\includegraphics[width=\textwidth]{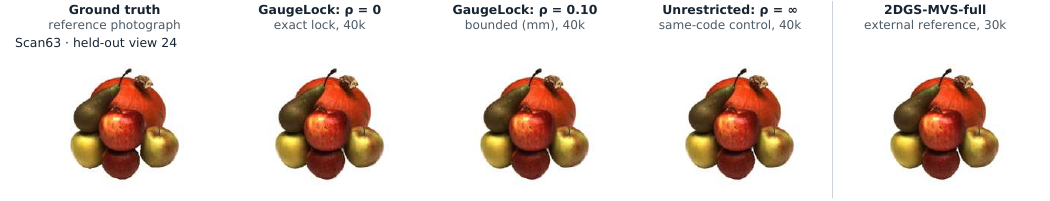}
\caption{\textbf{Held-out Scan63 rendering (view 24)}, full archived images with pixel-identical ground truth. GaugeLock branches share anchors, seed~1 and 40k steps; external 2DGS uses seed~0 and 30k steps without densification. Scene-average support errors are 0.378, 0.382, 0.616 and 1.430\,mm.}
\label{fig:qualitative}
\end{figure*}

The exceptions follow reference quality, consistent with the Lipschitz bound of Sec.~\ref{sec:certify}: free motion can help only where anchors are poor. Across scenes, the relative mesh change from locking, (lock$-$free)/free, rises with the anchors' own accuracy error (Spearman $r_s=\SpearmanRefBenefit$, $n=7$; descriptive). Scan\WorstAnchorScan, whose anchors are the least accurate (\WorstAnchorAcc\,mm versus a median of \MedianAnchorAcc\,mm), is the only scene where free centers give a better mesh (Fig.~\ref{fig:meshes}), and it has the largest PSNR gain from unlocking (Fig.~\ref{fig:qualitative}). Locking is a decision to trust the reference, and its benefit is bounded by how trustworthy the reference is. The external 2DGS reference moves centers a median of \MEDDISPtwodgs\,mm from the same anchors and reaches \MESHtwodgs\,mm under the same extractor; its different losses and schedule prevent attributing this gap to projection.

\subsection{Hard versus soft control}
\label{sec:softl2}
Proposition~\ref{prop:soft} says that a penalty matched in typical motion does not bound the worst case, and Proposition~\ref{prop:softcounterexample} that its tail follows the pressure tail. On Scan24, raising $\lambda_c$ from $10^{-3}$ to $10$ shrinks the median offset from 0.451 to 0.004\,mm, yet the maximum is still 0.70\,mm at the stiffest setting and 21.3\,mm at the weakest. The transferred $\lambda_c=0.01$ leaves 36--60\% of anchors beyond 0.10\,mm and maxima of 17--21\,mm (Table~\ref{tab:soft}), whereas hard maxima equal the radius up to float32 rounding (3\,ulp). Soft control attains higher PSNR on all three scenes, as expected of an aggregate budget that moves high-pressure anchors farther (Prop.~\ref{prop:soft}ii), and slightly better support on Scan37. What it cannot provide is a pointwise tolerance.

\begin{table}[t]
\centering\footnotesize
\caption{\textbf{Hard versus median-matched soft control} ($\lambda_c=0.01$, chosen on Scan24 by median offset only). Offsets in mm; ${>}0.10$: fraction of anchors beyond the hard radius. Hard maxima are $0.100000024$\,mm (float32); no tolerance-based hard fraction was recorded.}
\label{tab:soft}
\setlength{\tabcolsep}{3.6pt}
\begin{tabular}{@{}llrrrrr@{}}
\toprule
Scan & Control & PSNR & Supp. & Median & Max & ${>}0.10$\\
\midrule
24 & hard & 27.76 & \textbf{0.284} & 0.094 & \textbf{0.100} & --\\
   & soft & \textbf{28.01} & 0.306 & 0.131 & 20.52 & 59.7\%\\
37 & hard & 26.85 & 0.412 & 0.094 & \textbf{0.100} & --\\
   & soft & \textbf{27.16} & \textbf{0.410} & 0.109 & 16.93 & 52.8\%\\
63 & hard & 28.45 & \textbf{0.382} & 0.096 & \textbf{0.100} & --\\
   & soft & \textbf{29.45} & 0.383 & 0.068 & 19.05 & 36.1\%\\
\bottomrule
\end{tabular}
\end{table}

\subsection{Robustness, capacity and allocation}
\label{sec:seedrobust}
Across all nine scene--seed triplets (scans 24, 37, 63), the ordering $\rho=0\to0.10\to\infty$ holds for PSNR and support error. Relative to lock, seed-mean gains are 0.09\,dB\,/\,0.004\,mm at 0.10\,mm and 0.65\,dB\,/\,0.210\,mm for free centers; support standard deviations are at most 0.0045\,mm (Supp.~Table~\ref{tab:seedstudy}). With SH degree~3 the ordering persists and free-center support error falls from 0.567 to 0.500\,mm, but PSNR drops under the frozen schedule (Supp.~Table~\ref{tab:sh13}). A second co-located surfel per anchor changes PSNR by $-0.02$\,dB at $1.8\times$ cost. Allocating a 0.10\,mm mean budget by MVS confidence is indistinguishable from a shuffled allocation ($+0.007$\,dB, $-0.0007$\,mm); Proposition~\ref{prop:price} identifies pressure, not provider confidence, as the first-order allocation signal.

\subsection{Scene scale: preserved anchors, free background}
\label{sec:externaltransfer}
On four Tanks and Temples scenes~\cite{knapitsch2017tanks}, 2.08--2.17M foreground centers stay bitwise identical through 100k steps while a free background clones, splits and prunes; fitted-view RGB reaches 24.79\,dB / 0.813 SSIM. Against public geometry the locked subset has 50.6\% precision but 12.3\% recall: the certificate preserves the input exactly, gaps included. On eight Mip-NeRF~360 scenes~\cite{barron2022mipnerf360} with dense COLMAP anchors, held-out RGB reaches 24.16\,dB / 0.743 SSIM; because COLMAP saw every image, this is transductive geometry-assisted rendering, not strict novel-view synthesis. Courthouse failed a densification validator, and Kitchen and Caterpillar have no completed runs; all are reported in Supp.~\ref{app:externaltransfer}.

\section{Discussion and limitations}
\label{sec:discussion}
\paragraph{When to lock.}
The evidence supports a simple rule: lock, or allow a small radius, when the reference is better than what photometric fitting would produce, and expect to pay a fraction of a decibel. Locking preserves a reference's errors and holes as faithfully as its correct points, as Scan\WorstAnchorScan\ and the 12.3\% Tanks and Temples recall show. The pressure $\pi_i$ is a per-anchor diagnostic that needs no ground truth, but whether high pressure flags wrong anchors is untested here; Sec.~\ref{sec:cost} states it as a prediction, not a finding. A radius is an application tolerance, not a universal hyperparameter, and 0.10\,mm on DTU is not a cross-dataset recommendation.

\paragraph{What the guarantees do not say.}
Theorem~\ref{thm:plane} and its corollaries constrain \emph{where} rendered depth and extracted surfaces can lie, not how accurate they are; the containment bound is loose relative to measured errors. They hold for median depth, which our extractor uses, and not for expected depth, which averages intersections on different planes. Low-opacity anchors keep their coordinates while contributing nothing visible, so identity, visible coverage and accurate surfaces remain distinct properties. Proposition~\ref{prop:price} is local and first order, and it assumes a smooth, nondegenerate loss; L1, the $1/255$ cutoff and depth sorting make the rendering loss nonsmooth, so $\pi_i$ prices an idealization. Propositions~\ref{prop:price} and~\ref{prop:soft} describe constrained optima, not the projected-Adam iterates we train: at $\rho=0.10$\,mm the median offset is \MedDispTenMin--\MedDispTenMax\,mm on every scene, so at least half of the anchors are inactive, which at a KKT point would require a vanishing gradient. Propositions~\ref{prop:soft} and~\ref{prop:softcounterexample} explain why median-matched soft control can have heavy tails, given heavy-tailed pressures, but they do not rank soft against hard control in quality; soft control reached higher PSNR in all three tests.

\paragraph{Scope of the evidence.}
We evaluate seven of the fifteen standard DTU scans with one seed (three seeds on three scans), one anchor provider, and one tangent-surfel recipe with frozen normals, cached visibility and no densification. There is no controlled anchor-corruption experiment, the external 2DGS reference shares extraction but not its training recipe, and we do not compare against geometry-optimized methods such as PGSR, GOF or QGS under matched settings. The scene-scale runs establish feasibility with two million preserved anchors, not superiority.

\section{Conclusion}
GaugeLock-GS turns the question of how far Gaussian optimization may move measured geometry into a hard per-step contract and gives that contract two meanings. As a certificate, a normal tolerance bounds where rendered depth can lie, and tangential motion leaves the supporting planes unchanged. As a price, the first-order training-loss value of the tolerance is a per-anchor pressure, computable in one gradient pass over the training views, while a quadratic penalty controls only an aggregate budget and leaves the heavy displacement tails we measure. On DTU, preserving a good reference costs well under a decibel and preserves better surfaces; preserving a poor one preserves its errors.
\label{body:end}%

{\small
\bibliographystyle{ieeenat_fullname}
\bibliography{references}
}
\clearpage
\maketitlesupplementary
\setcounter{figure}{0}
\setcounter{table}{0}
\setcounter{equation}{0}
\setcounter{theorem}{0}
\renewcommand{\thefigure}{S\arabic{figure}}
\renewcommand{\thetable}{S\arabic{table}}
\renewcommand{\theequation}{S\arabic{equation}}
\renewcommand{\thetheorem}{S\arabic{theorem}}
\def\theHfigure{S\arabic{figure}}
\def\theHtable{S\arabic{table}}
\def\theHequation{S\arabic{equation}}
\def\theHtheorem{S\arabic{theorem}}
\appendix
\section{Proofs and numerical realization}
\label{app:proofs}
\label{app:math}
Statements of the main paper keep their numbers; supplementary statements are numbered S1, S2, \dots. Throughout, $\bm\mu_i=\bm x_i+\Delta\bm x_i$, $a_i=\bm n_i^\top\Delta\bm x_i$ and $P_i=I-\bm n_i\bm n_i^\top$. All statements hold in exact arithmetic; float32 adds rounding of a few ulp (Sec.~\ref{app:numerical}).

\subsection{Projection, feasibility and set-level bounds}
For a nonempty closed convex $\cC\subset\R^3$ the minimizer in Eq.~\eqref{eq:projection} exists, is unique and lies in $\cC$. Hence if $\Delta\bm x_i^0\in\cC_i$, every iterate is feasible whatever the optimizer proposes. For the ball, $\Pi_{\cB_\rho}(\bm z)=\min(1,\rho/\|\bm z\|)\,\bm z$; evaluating the division only on the exterior branch avoids an additive $\epsilon$, and $\rho=0$ reuses $\bm x_i$ directly, so locked centers are bitwise exact.

\begin{lemma}[Separable cylinder projection]
\label{lem:cylinder}
For a unit $\bm n$, $P=I-\bm n\bm n^\top$ and $\cK(\rho_\perp,\rho_\parallel)=\{\bm d:|\bm n^\top\bm d|\le\rho_\perp,\ \|P\bm d\|\le\rho_\parallel\}$,
\begin{equation}
 \Pi_{\cK}(\bm z)=\operatorname{clip}\big(\bm n^\top\bm z,-\rho_\perp,\rho_\perp\big)\,\bm n+\min\!\Big(1,\frac{\rho_\parallel}{\|P\bm z\|}\Big)P\bm z .
 \label{eq:cylinderproj}
\end{equation}
with the second term $\bm 0$ when $P\bm z=\bm 0$.
\end{lemma}
\begin{proof}
Write $\bm d=a\bm n+\bm b$ and $\bm z=a_z\bm n+\bm b_z$ with $\bm b,\bm b_z\perp\bm n$. Then $\|\bm d-\bm z\|^2=(a-a_z)^2+\|\bm b-\bm b_z\|^2$, and $\bm d\in\cK$ if and only if $|a|\le\rho_\perp$ and $\|\bm b\|\le\rho_\parallel$. Objective and constraints both separate, so the minimizer pairs the projection of $a_z$ onto an interval with the projection of $\bm b_z$ onto a disk, which are the two terms of Eq.~\eqref{eq:cylinderproj}.
\end{proof}
With $\rho_\perp=0$ and $\rho_\parallel=\infty$ the projection is $P\bm z$: centers slide freely within their anchor tangent planes, and by Theorem~\ref{thm:plane} rendered median depth stays exactly on those planes.

\begin{proposition}[Set-level bounds]
\label{prop:hausdorff}
\label{prop:truth}
Let $X_0=\{\bm x_i\}$ and $X=\{\bm\mu_i\}$ be in persistent one-to-one correspondence with $\|\Delta\bm x_i\|\le\rho_i\le\rho_{\max}$. Then $d_H(X,X_0)\le\rho_{\max}$, and if $d_H(X_0,S)\le\bar\delta$ for a nonempty compact $S$, then $d_H(X,S)\le\bar\delta+\rho_{\max}$.
\end{proposition}
\begin{proof}
Each $\bm\mu_i$ lies within $\rho_{\max}$ of $\bm x_i$ and conversely, which bounds both directed distances. The second claim is the triangle inequality of the Hausdorff metric on nonempty compact sets.
\end{proof}
The bound does not say that motion worsens geometry; an offset may correct anchor error. One-to-one identity is essential: it is lost under unconstrained birth, pruning or merging.

\begin{proposition}[Stability of fixed-set distance scores]
\label{prop:scorestability}
For a fixed nonempty finite query set $Y$, let $A(X;Y)=\frac1N\sum_i d(\bm\mu_i,Y)$ and $C(Y;X)=\frac1{|Y|}\sum_{\bm y\in Y}d(\bm y,X)$. Then $|A(X;Y)-A(X_0;Y)|\le\frac1N\sum_i\|\Delta\bm x_i\|$ and $|C(Y;X)-C(Y;X_0)|\le\rho_{\max}$.
\end{proposition}
\begin{proof}
Distance to a set is 1-Lipschitz, which bounds the change of each accuracy term by $\|\Delta\bm x_i\|$. For completeness, $|d(\bm y,X)-d(\bm y,X_0)|\le d_H(X,X_0)\le\rho_{\max}$ by Proposition~\ref{prop:hausdorff}.
\end{proof}
The official DTU evaluator adds masks, downsampling and outlier thresholds, so Proposition~\ref{prop:scorestability} interprets rather than replaces the measured support scores. For a fixed query set it confines the ratio of accuracy change to mean displacement to $[-1,1]$; the measured \AccConvTen--\AccConvFree\% (Sec.~\ref{sec:results}) suggest that most displacement does not carry centers away from the true surface, as Corollary~\ref{cor:budget} allows for tangential motion; cancellation across anchors and the evaluator's thresholds also lower the ratio.

\paragraph{Nested budgets.} If $\bm\rho^{(1)}\le\bm\rho^{(2)}$ elementwise, the feasible sets are nested, so the globally optimal training loss satisfies $\cL^\star_{\mathrm{glob}}(\bm\rho^{(2)})\le\cL^\star_{\mathrm{glob}}(\bm\rho^{(1)})$. This concerns the training objective, not held-out quality, and says nothing about finite-time Adam iterates of the nonconvex problem.

\subsection{Rendered depth: proof of Theorem~\ref{thm:plane}}
\paragraph{Rasterizer facts.} We use the public 2DGS rasterizer~\cite{huang20242dgs} at commit \texttt{e0ed020} with scale modifier 1, as our renderer uses it; the facts below are read from its forward kernel. Surfel $j$ has local frame $\bm\mu_j+\sigma_{j1}s_1\bm t_{j1}+\sigma_{j2}s_2\bm t_{j2}$, where $\bm t_{j1},\bm t_{j2}$ is an orthonormal basis of $\bm n_j^\perp$ (our parameterization freezes the normal) and $\sigma_{jk}=d_je^{\bar g_{jk}}\le\sigma_j^{\max}$. For pixel $u$ the kernel
(F1)~computes the local coordinates $\bm s=(s_1,s_2)$ of the intersection of $u$'s ray with surfel $j$'s plane, and that intersection's camera depth, which it uses for every contribution (a variant substituting the center depth for low-pass contributions is commented out);
(F2)~admits the contribution only if $\min\{0.99,\alpha_je^{-\varrho/2}\}\ge1/255$, where $\varrho=\min\{\|\bm s\|^2,2\|\bm q\|^2\}$ and $\bm q$ is the pixel offset of the surfel's low-pass center, the center of the screen-space bounding box of its projected cutoff ellipse (close to, but not exactly, the projection of $\bm\mu_j$); a near-plane test, tile culling and early termination can reject further contributions;
(F3)~sets the median depth to the depth of the last admitted contribution processed while the transmittance before it exceeds $1/2$, and to $0$ if there is none.
Rasterizer pixel $u$ lies on the ray through intrinsic image coordinates $u+(\frac12,\frac12)$: our projection maps $x=f_xX/Z+c_x$ to $2x/W-1$, which the kernel's $((v+1)W-1)/2$ returns as $x-\frac12$.

\begin{proof}[Proof of Theorem~\ref{thm:plane}]
By (F3) and (F1), $\bm p(u)$ is the intersection computed for one admitted surfel $j$, so $\bm p(u)=\bm\mu_j+\sigma_{j1}s_1\bm t_{j1}+\sigma_{j2}s_2\bm t_{j2}$ and $\bm n_j^\top(\bm p(u)-\bm\mu_j)=0$. Substituting $\bm\mu_j=\bm x_j+\Delta\bm x_j$ gives Eq.~\eqref{eq:plane}. Because $\Delta\bm x_j\in\cC_j$, $|\bm n_j^\top\Delta\bm x_j|\le\rho^{(j)}_\perp$; for $\cB_\rho$, Cauchy--Schwarz gives $\rho^{(j)}_\perp=\rho$, attained at $\rho\bm n_j$. If $\alpha_je^{-\|\bm s\|^2/2}\ge1/255$, then $\|\bm s\|\le\kappa_j$ and $\|\bm p(u)-\bm\mu_j\|^2=\sigma_{j1}^2s_1^2+\sigma_{j2}^2s_2^2\le(\sigma_j^{\max})^2\|\bm s\|^2$. Finally $\alpha_j\le1$ gives $\kappa_j\le\sqrt{2\ln255}<3.33$.
\end{proof}

\begin{remark}[Low-pass contributions, other rasterizers, expected depth]
A contribution admitted through the low-pass term still satisfies Eq.~\eqref{eq:plane}, but $\|\bm s\|$ may exceed $\kappa_j$ at grazing angles; admission then only places the low-pass center within $\sqrt{\ln(255\alpha_j)}<2.36$ pixels of $u$. Rasterizers that report the center depth for such contributions satisfy Eq.~\eqref{eq:plane} for object-space contributions only. Expected depth averages intersections with different planes and is not confined to any one of them, so Theorem~\ref{thm:plane} concerns median-depth rendering, which our extractor fuses.
\end{remark}

\subsection{Proof of Corollary~\ref{cor:budget}}
Let $f$ be the signed distance to $S$ and $\bm\nu$ its unit normal field. Because $S$ is a closed $C^2$ surface with reach $R$, every point within distance $R$ of $S$ has a unique nearest point $\xi(\bm y)$ on $S$, and the principal curvatures satisfy $|k_l|\le1/R$~\cite{federer1959curvature}. The map $(\bm z,s)\mapsto\bm z+s\bm\nu(\bm z)$ from $S\times(-R,R)$ onto $\{|f|<R\}$ is therefore a $C^1$ bijection whose differential is invertible, since $1-sk_l>0$. Its inverse is $C^1$, so $\nabla f=\bm\nu\circ\xi$ is $C^1$ and $f$ is $C^2$ on the whole two-sided tube~\cite{krantz1981distance}. At a point with $|f|\le t$ the Hessian of $f$ has eigenvalues $0$ and $-k_l/(1-k_lf)$, with $k_l$ taken at the nearest point~\cite[Lemma~14.17]{gilbarg2001elliptic}, so $\|\nabla^2f\|\le1/(R-t)$.
\begin{proof}
Let $\bm v=\bm p-\bm x_j$. The segment $[\bm x_j,\bm p]$ lies in $\{|f|\le t\}$, so Taylor's theorem with the Hessian bound gives
\[
 |f(\bm p)|\le|f(\bm x_j)|+|\nabla f(\bm x_j)^\top\bm v|+\frac{\|\bm v\|^2}{2(R-t)} .
\]
Here $|f(\bm x_j)|=\delta_j$ and $\nabla f(\bm x_j)=\bm\nu_j$, the unit normal of $S$ at the point nearest $\bm x_j$. Since $\bm p$ lies on surfel $j$'s plane, $\bm v=a_j\bm n_j+\bm w$ with $\bm w=P_j\Delta\bm x_j+(\bm p-\bm\mu_j)\perp\bm n_j$ and $\|\bm w\|\le\|P_j\Delta\bm x_j\|+r$. Then $|\bm\nu_j^\top\bm v|\le|a_j||\bm\nu_j^\top\bm n_j|+|(P_j\bm\nu_j)^\top\bm w|\le|a_j|\cos\theta_j+\|\bm w\|\sin\theta_j$. Finally $\|\bm v\|\le\|\Delta\bm x_j\|+r$ and $d(\bm p,S)=|f(\bm p)|$, which gives Eq.~\eqref{eq:budget}; $r=0$ and $\bm p=\bm\mu_j$ give the center bound.
\end{proof}
\paragraph{Local version.} The proof uses $S$ only near the segment $[\bm x_j,\bm p]$. If $S'\subseteq S$ is an open $C^2$ patch whose signed distance $f'$ is $C^2$ with $\|\nabla^2f'\|\le1/(R-t)$ on a convex neighborhood of the segment, and the point of $S$ nearest $\bm x_j$ lies in $S'$, the same argument gives Eq.~\eqref{eq:budget}, because $|f'(\bm x_j)|=\delta_j$ and $d(\bm p,S)\le d(\bm p,S')=|f'(\bm p)|$. Creases and boundaries of $S$ away from the segment, as on DTU objects and open scans, therefore do not matter.

\subsection{TSDF containment}
\begin{corollary}[TSDF containment]
\label{cor:containment}
Fuse median-depth maps $D_k$ into a TSDF with voxel size $h$ and truncation $\eta$ as Open3D's TSDF volumes do (we use \texttt{ScalableTSDFVolume}, whose units run the integration kernel of \texttt{UniformTSDFVolume}): a voxel $\bm c$ at depth $z_k(\bm c)$ in view $k$ reads the depth of the pixel $u$ whose integer intrinsic coordinates are nearest its projection, forms the ray distance $s_k(\bm c)=(D_k(u)-z_k(\bm c))\,\ell_k(u)$, where $\ell_k(u)$ is the ray length per unit depth through those coordinates, and is updated with $\min\{1,s_k/\eta\}$ only if $D_k(u)>0$ and $s_k>-\eta$; marching cubes skips every cube with a zero-weight corner. Then every vertex $\bm v$ of the extracted mesh satisfies $\|\bm v-\bm p_k(u)\|<\eta+h+\epsilon_{\mathrm{px}}$ for some view $k$ and pixel $u$, where $\bm p_k(u)$ is the median-depth point of Theorem~\ref{thm:plane} and $\epsilon_{\mathrm{px}}$ bounds one pixel's footprint $z_k(\bm c)\sqrt{f_x^{-2}+f_y^{-2}}$ over voxels with negative TSDF. If surfel $j$ produced $\bm p_k(u)$, the vertex lies within $\rho^{(j)}_\perp+\eta+h+\epsilon_{\mathrm{px}}$ of anchor $j$'s tangent plane and, under object-space admission, within $\|\Delta\bm x_j\|+r_j+\eta+h+\epsilon_{\mathrm{px}}$ of $\bm x_j$.
\end{corollary}
\begin{proof}
Marching cubes places $\bm v$ on a cube edge $[\bm c^-,\bm c^+]$ whose endpoints carry nonzero weight and TSDF values $F(\bm c^-)<0\le F(\bm c^+)$, so $\|\bm v-\bm c^-\|\le h$. $F(\bm c^-)$ averages accepted truncated values, so some view $k$ accepted $-\eta<s_k(\bm c^-)<0$ at a pixel $u$; write $z=z_k(\bm c^-)$ and $D=D_k(u)<z$. Let $\tilde{\bm p}$ and $\bm c'$ be the points at depths $D$ and $z$ on the ray through $u$'s integer intrinsic coordinates. Then $\|\tilde{\bm p}-\bm c'\|=|s_k(\bm c^-)|<\eta$. Since $\bm c^-$ projects within half a pixel of those coordinates in each axis, $\|\bm c'-\bm c^-\|\le\frac12z\sqrt{f_x^{-2}+f_y^{-2}}$. The rasterizer's ray for $u$ passes through $u+(\frac12,\frac12)$ (Rasterizer facts), so $\|\bm p_k(u)-\tilde{\bm p}\|=\frac12D\sqrt{f_x^{-2}+f_y^{-2}}$. The triangle inequality gives the first claim; Theorem~\ref{thm:plane} and $\|\bm p_k(u)-\bm x_j\|\le\|\bm p_k(u)-\bm\mu_j\|+\|\Delta\bm x_j\|$ give the others. Removing components or culling vertices preserves all bounds. With matching pixel conventions, half a pixel's footprint suffices.
\end{proof}
On all seven scans the protocol uses $h=1.19$\,mm and $\eta=5h=5.94$\,mm. At $576\times416$ the focal lengths are about 1040 and 1000\,px, so a pixel spans about $0.84$\,mm at the $0.61$\,m distance from the training cameras to their focus point, and the bound is about $8$\,mm, an order of magnitude above the measured mesh errors: the corollary limits \emph{where} surface can appear, not how accurate it is.

\subsection{Proof of Proposition~\ref{prop:price}}
Fix a product $U=U_X\times U_\Omega$ of compact convex neighborhoods of $\bm 0$ and $\bm\omega^\star$ on which $\cL$ is $C^2$ with Hessian norm at most $M$ and, by nondegeneracy, $\cL(\bm 0,\bm\omega)\ge\cL(\bm 0,\bm\omega^\star)+\frac m2\|\bm\omega-\bm\omega^\star\|^2$ on $U_\Omega$ for some $m>0$. Let $\cL^\star(\bm\rho)$ be the minimum of $\cL$ over the feasible points of $U$, so $\cL^\star(\bm 0)=\cL(\bm 0,\bm\omega^\star)$, and write $\bm g_i=\nabla_{\Delta\bm x_i}\cL(\bm 0,\bm\omega^\star)$, $\pi_i=\|\bm g_i\|$.
\begin{proof}
\emph{Upper bound.} For small $\epsilon\|\bm e\|$ the point $\Delta\bm x_i=-\epsilon e_i\bm g_i/\pi_i$ ($\bm 0$ if $\pi_i=0$), $\bm\omega=\bm\omega^\star$ is feasible and in $U$, and Taylor's theorem gives $\cL\le\cL^\star(\bm 0)-\epsilon\sum_ie_i\pi_i+\frac M2\epsilon^2\|\bm e\|^2$.
\emph{Lower bound.} For feasible $(\Delta\bm X,\bm\omega)\in U$ let $\tau=\|\bm\omega-\bm\omega^\star\|$; then $(\bm 0,\bm\omega)\in U$ because $U$ is a product. Expand in $\Delta\bm X$ about $(\bm 0,\bm\omega)$ and bound the linear term by Cauchy--Schwarz on the whole offset block, $\nabla_{\Delta\bm X}\cL(\bm 0,\bm\omega)^\top\Delta\bm X\ge-\sum_i\pi_i\|\Delta\bm x_i\|-M\tau\|\Delta\bm X\|$, with $\|\Delta\bm x_i\|\le\epsilon e_i$:
\begin{align*}
\cL(\Delta\bm X,\bm\omega)\ge{}&\cL^\star(\bm 0)-\epsilon\textstyle\sum_ie_i\pi_i\\
&+\tfrac m2\tau^2-M\epsilon\|\bm e\|\tau-\tfrac M2\epsilon^2\|\bm e\|^2 ,
\end{align*}
and minimizing over $\tau\ge0$ gives $\cL^\star(\epsilon\bm e)\ge\cL^\star(\bm 0)-\epsilon\sum_ie_i\pi_i-(\frac{M^2}{2m}+\frac M2)\epsilon^2\|\bm e\|^2$. Here $M$ and $m$ describe the idealized loss, so the expansion is asymptotic, not a quantitative statement at $0.10$\,mm.
\emph{Positive radii.} Anchors with $\rho_k=0$ are fixed and eliminated as variables. With constraints $c_i=\frac12(\|\Delta\bm x_i\|^2-\rho_i^2)\le0$ and all $\rho_i>0$, active constraint gradients $\Delta\bm x_i\ne\bm 0$ occupy disjoint coordinates, so LICQ holds. Under strict complementarity and second-order sufficiency the solution is locally $C^1$ in $\bm\rho$, and $\partial\cL^\star/\partial\rho_i$ equals the $\rho_i$-derivative of the Lagrangian, $-\lambda_i\rho_i$~\cite{fiacco1983introduction,bonnans2000perturbation}. Stationarity at that solution gives $\nabla_{\Delta\bm x_i}\cL=-\lambda_i\Delta\bm x_i$, so $\lambda_i\rho_i=\|\nabla_{\Delta\bm x_i}\cL\|$ if anchor $i$ is active and $\lambda_i=0$ otherwise.
\end{proof}

\begin{corollary}[First-order allocation]
\label{cor:allocation}
Among radii with $\sum_i\rho_i=N\bar\rho$ and $0\le\rho_i\le\rho_{\max}$, the first-order gain $\sum_i\pi_i\rho_i$ of Eq.~\eqref{eq:price} is maximized by granting $\rho_{\max}$ in decreasing order of $\pi_i$ until the budget is spent.
\end{corollary}
\begin{proof}
If $\pi_k>\pi_l$, $\rho_k<\rho_{\max}$ and $\rho_l>0$, moving $\min(\rho_{\max}-\rho_k,\rho_l)$ of radius from $l$ to $k$ stays feasible and raises the gain, so an optimal allocation is greedy in $\pi$.
\end{proof}
The uncertainty-adaptive radii of Sec.~\ref{sec:adaptive} stay within $[\rho_{\min},\rho_{\max}]$, so every bound above applies with $\rho_{\max}$; they allocate by provider confidence, which Corollary~\ref{cor:allocation} does not identify as the first-order signal.

\subsection{Proofs for soft control}
\begin{proof}[Proof of Proposition~\ref{prop:soft}]
Let $b(\bm z)=\frac1N\sum_i\|\Delta\bm x_i\|^2$ and let $\bm z^\star$ locally minimize $\cL+\lambda b$, with $r_\lambda^2=b(\bm z^\star)$. (i)~For $\bm z$ near $\bm z^\star$ with $b(\bm z)\le r_\lambda^2$, $\cL(\bm z)\ge\cL(\bm z^\star)+\lambda\big(b(\bm z^\star)-b(\bm z)\big)\ge\cL(\bm z^\star)$~\cite{everett1963generalized}. (ii)~Moving one anchor by $\sqrt Nr_\lambda$ and no other gives $b=r_\lambda^2$; stationarity in $\Delta\bm x_i$ reads $\nabla_{\Delta\bm x_i}\cL+\frac{2\lambda}N\Delta\bm x_i=\bm 0$. (iii)~For $\rho>0$ LICQ holds, so local minimizers are KKT points. With constraints $\frac12(\|\Delta\bm x_i\|^2-\rho^2)\le0$, a KKT point satisfies $\nabla_{\Delta\bm x_i}\cL+\lambda_i\Delta\bm x_i=\bm 0$, $\lambda_i\ge0$, $\lambda_i(\|\Delta\bm x_i\|^2-\rho^2)=0$. A nonzero gradient forces $\lambda_i>0$, hence $\|\Delta\bm x_i\|=\rho$ and $\lambda_i=\|\nabla_{\Delta\bm x_i}\cL\|/\rho$.
\end{proof}

\begin{proposition}[Soft displacement inherits the pressure tail]
\label{prop:softcounterexample}
Consider the local model $\cL(\Delta\bm X)=\sum_i\big(\bm g_i^\top\Delta\bm x_i+\frac\beta2\|\Delta\bm x_i\|^2\big)$ with $\beta\ge0$ and $\pi_i=\|\bm g_i\|$. The soft minimizer is $\Delta\bm x_i=-\bm g_i/(\beta+2\lambda/N)$, so every quantile of $\|\Delta\bm x_i\|$ is the same quantile of $\pi_i$ divided by $\beta+2\lambda/N$, and $\max_i\|\Delta\bm x_i\|/\operatorname{med}_i\|\Delta\bm x_i\|=\max_i\pi_i/\operatorname{med}_i\pi_i$. For any $\lambda$, a median matched to a target therefore leaves the maximum unbounded as $\max_i\pi_i$ grows. The ball minimizer is $\Delta\bm x_i=-\min(\rho,\pi_i/\beta)\,\bm g_i/\pi_i$ (with $\pi_i/0=\infty$, and $\bm 0$ if $\pi_i=0$), whose maximum never exceeds $\rho$.
\end{proposition}
\begin{proof}
Both problems separate over anchors. The soft objective $\bm g_i^\top\bm d+(\frac\beta2+\frac\lambda N)\|\bm d\|^2$ is minimized at $\bm d=-\bm g_i/(\beta+2\lambda/N)$. For fixed $\|\bm d\|=s$, Cauchy--Schwarz makes $\bm d=-s\bm g_i/\pi_i$ optimal, and $-\pi_is+\frac\beta2s^2$ is minimized over $s\in[0,\rho]$ at $s=\min(\rho,\pi_i/\beta)$.
\end{proof}
The measured soft maxima are 155--280 times the medians (Table~\ref{tab:soft}). Under this model that requires pressures with a comparably heavy tail, a prediction that measuring $\pi_i$ at lock can test. Because the model is local, it explains the shape of the tail, not the size of 20\,mm excursions.

\subsection{Preserved foreground with a free background}
For nonempty sets let $\vec d_H(A,B)=\sup_{\bm a\in A}d(\bm a,B)$ be the directed Hausdorff distance.
\begin{proposition}[Mixed-population certificate]
\label{prop:mixedpopulation}
At any iteration, let $A=\{\bm x_i+\Delta\bm x_i\}_{i=1}^N$ be persistent anchored centers with $\|\Delta\bm x_i\|\le\rho_i$, let $B$ be any finite free population and $U=A\cup B$. Then
\begin{equation}
 d_H(A,X_0)\le\rho_{\max},\qquad \vec d_H(X_0,U)\le\rho_{\max}.
 \label{eq:mixedcertificate}
\end{equation}
No finite bound on $\vec d_H(U,X_0)$ follows without a constraint on $B$. If $\rho_i=0$ for every anchor, $X_0=A\subseteq U$ regardless of births, clones, splits, pruning or center updates applied only to $B$.
\end{proposition}
\begin{proof}
Proposition~\ref{prop:hausdorff} gives the first inequality. Since $A\subseteq U$, $d(\bm x,U)\le d(\bm x,A)$ for every $\bm x\in X_0$. A single free point far from the bounded set $X_0$ makes $\vec d_H(U,X_0)$ arbitrarily large.
\end{proof}
Background topology therefore cannot invalidate the anchor fingerprint, but the contract must not be attributed to the union or to an extracted surface; Theorem~\ref{thm:plane} applies only to pixels whose median contribution comes from an anchored surfel.

\subsection{Numerical realization}
\label{app:numerical}
The primary $\rho=0.10$\,mm runs on scans 24, 37 and 63 report a maximum offset norm of $0.10000002384185791$\,mm and a stored maximum violation of $2.2351741790771484\times10^{-8}$\,mm, three float32 ulps above the stored radius, from rounding in the projected norm. The two are separately recorded fields; the violation uses the numerical radius and need not equal the exported maximum minus the decimal radius. No floating-point tolerance was declared before evaluation, so we report the measured extrema without a tolerance-defined violation fraction. These final-run summaries do not cover intermediate optimizer steps. Table~\ref{tab:softl2} gives the full hard-versus-soft record.

\begin{table*}[t]
\centering
\caption{\textbf{Hard 0.10\,mm contract versus median-matched soft control} (full record of Table~\ref{tab:soft}). $\lambda_c=0.01$ is selected on Scan24 using only the final median center displacement and transferred unchanged to scans 37 and 63. $\dagger$: no fraction under a declared floating-point tolerance was recorded for hard runs; it is not reported as zero.}
\label{tab:softl2}
\small
\setlength{\tabcolsep}{4.6pt}
\begin{tabular}{llrrrrrr}
\toprule
Scan & Center control & PSNR$\uparrow$ & Support$\downarrow$ & Median (mm) & p95 (mm) & Max (mm) & Fraction $>0.10$\,mm \\
\midrule
24 & Hard $\rho=0.10$ & 27.7646 & 0.2843 & 0.0937 & 0.1000 & 0.100000024 & --$^\dagger$ \\
24 & Soft $\lambda_c=0.01$ & 28.0114 & 0.3056 & 0.1308 & 0.5703 & 20.5207 & 0.5972 \\
\midrule
37 & Hard $\rho=0.10$ & 26.8475 & 0.4121 & 0.0944 & 0.1000 & 0.100000024 & --$^\dagger$ \\
37 & Soft $\lambda_c=0.01$ & 27.1597 & 0.4098 & 0.1089 & 0.5717 & 16.9280 & 0.5284 \\
\midrule
63 & Hard $\rho=0.10$ & 28.4461 & 0.3819 & 0.0958 & 0.1000 & 0.100000024 & --$^\dagger$ \\
63 & Soft $\lambda_c=0.01$ & 29.4479 & 0.3830 & 0.0679 & 0.3510 & 19.0487 & 0.3606 \\
\bottomrule
\end{tabular}
\end{table*}

\section{Supplementary Experimental Evidence}

This section reports the complete measured rows behind the radius sweep, the common-extractor surfaces and the capacity controls, together with elapsed times, the all-view Scan24 diagnostics and the scene-scale transfers.  Unless explicitly labeled otherwise, geometry is in DTU world millimeters and lower is better.  The primary protocol remains the leakage-controlled 42/7 split.

\subsection{Full-precision radius sweep}
\label{app:frontierfull}
Table~\ref{tab:frontierfull} lists every primary operating point at full precision; Table~\ref{tab:main} rounds the same values.

\begin{table*}[h]
\centering
\caption{\textbf{Full-precision matched radius sweep.} Held-out PSNR (dB) / center-support DTU overall error (mm); seed~1, 40k steps. Bold: best per scene and metric.}
\label{tab:frontierfull}
\small
\setlength{\tabcolsep}{7pt}
\begin{tabular}{lcccc}
\toprule
Scan & $\rho=0$ & $\rho=0.10$ & $\rho=0.25$ & $\rho=\infty$ \\
\midrule
24 & 27.6736 / \textbf{0.2789} & 27.7646 / 0.2843 & 27.8044 / 0.3059 & \textbf{28.0262} / 0.5108 \\
37 & 26.7734 / \textbf{0.4093} & 26.8475 / 0.4121 & 26.8550 / 0.4258 & \textbf{26.9842} / 0.5754 \\
40 & 27.6396 / \textbf{0.2764} & 27.7392 / 0.2806 & 27.8336 / 0.2997 & \textbf{28.2215} / 0.4777 \\
55 & 26.4159 / \textbf{0.2762} & 26.5080 / 0.2837 & 26.6402 / 0.3109 & \textbf{27.4565} / 0.5693 \\
63 & 28.3034 / \textbf{0.3779} & 28.4461 / 0.3819 & 28.5700 / 0.4018 & \textbf{29.6478} / 0.6159 \\
65 & 27.0451 / \textbf{0.3637} & 27.0685 / 0.3695 & 27.1174 / 0.3922 & \textbf{27.4154} / 0.6262 \\
69 & 22.7342 / \textbf{0.2722} & 22.7804 / 0.2781 & 22.8335 / 0.3000 & \textbf{23.4072} / 0.5616 \\
\midrule
Mean & 26.6550 / \textbf{0.3221} & 26.7363 / 0.3272 & 26.8077 / 0.3481 & \textbf{27.3084} / 0.5624 \\
 
\bottomrule
\end{tabular}
\end{table*}

\subsection{Common extracted surfaces}
\label{app:commonmesh}
Table~\ref{tab:commonmeshfull} contains the primary post50 overall error for every scene and representation.  Raw and post50 meshes were both evaluated, but post50 was frozen as primary before inspecting scores.  The extraction rule is method-independent within a scene and uses no rendered-alpha gate.

\begin{table*}[h]
\centering
\caption{\textbf{Per-scene common-surface DTU overall error (mm).}  All entries use 42 training cameras, median rendered depth, the same bounded TSDF rule, and the common post50 component policy.}
\label{tab:commonmeshfull}
\small
\setlength{\tabcolsep}{7pt}
\begin{tabular}{lrrrrr}
\toprule
Scan & $\rho=0$ & $\rho=0.10$ & $\rho=0.25$ & $\rho=\infty$ & 2DGS (external) \\
\midrule
24 & \textbf{0.4858} & 0.5026 & 0.4987 & 0.6334 & 0.9440 \\
37 & \textbf{0.8434} & 0.8508 & 0.8472 & 0.9025 & 1.1609 \\
40 & 0.4298 & 0.4291 & \textbf{0.4288} & 0.4955 & 0.9476 \\
55 & \textbf{0.3937} & 0.3979 & 0.4076 & 0.5507 & 0.8034 \\
63 & 0.9239 & 0.9268 & 0.9247 & \textbf{0.9057} & 1.4710 \\
65 & \textbf{0.8943} & 0.9511 & 0.9639 & 1.2551 & 1.9279 \\
69 & \textbf{0.5174} & 0.5254 & 0.5351 & 0.7145 & 1.0963 \\
\midrule
Mean & \textbf{0.6412} & 0.6548 & 0.6580 & 0.7796 & 1.1930 \\
 
\bottomrule
\end{tabular}
\end{table*}

\subsection{Recorded elapsed times}
Table~\ref{tab:elapsed} summarizes archived \texttt{elapsed\_seconds} for the main 40k radius branches. These values describe the completed runs. The GPU model and exact timer boundary were not established from these records, so they do not support cross-method speed rankings or a hardware-normalized performance claim.

\begin{table}[t]
\centering
\caption{\textbf{Historical 40k run times.} Range across the four primary radius branches, in minutes; no new timing experiment.}
\label{tab:elapsed}
\small
\begin{tabular}{lrr}
\toprule
Scene & Minimum & Maximum \\
\midrule
Scan24 & 45.22 & 46.23 \\
Scan37 & 26.15 & 26.61 \\
Scan40 & 36.97 & 38.25 \\
Scan55 & 25.75 & 26.43 \\
Scan63 & 23.57 & 23.76 \\
Scan65 & 21.91 & 22.26 \\
Scan69 & 28.28 & 28.64 \\
\bottomrule
\end{tabular}
\end{table}

\subsection{Appearance-capacity controls}
\label{app:capacity}
Table~\ref{tab:sh13} averages scans 24, 37, and 63.  SH3 consumes 1.86$\times$ peak memory and 1.22$\times$ runtime relative to SH1 under the frozen implementation.  Although SH3 reduces unrestricted drift, it retains the key within-SH ordering: increased center freedom improves PSNR and worsens geometry.

\begin{table}[h]
\centering
\caption{\textbf{SH1 versus SH3 macro control} on scans 24/37/63 at 40k.}
\label{tab:sh13}
\small
\setlength{\tabcolsep}{5pt}
\begin{tabular}{lrrr}
\toprule
SH & $\rho$ & PSNR$\uparrow$ & DTU$\downarrow$ \\
\midrule
1 & 0 & 27.5835 & \textbf{0.3554} \\
1 & 0.10 & 27.6861 & 0.3594 \\
1 & $\infty$ & \textbf{28.2194} & 0.5674 \\
\midrule
3 & 0 & 26.4954 & \textbf{0.3554} \\
3 & 0.10 & 26.6385 & 0.3590 \\
3 & $\infty$ & \textbf{27.0084} & 0.5001 \\
\bottomrule
\end{tabular}
\end{table}

Table~\ref{tab:k12} is the completed Scan24 40k $K=1$ versus $K=2$ pilot.  The paired mean changes are $-0.019$ dB PSNR and $-0.0107$ mm DTU; $K=2$ costs 1.83$\times$ memory and 1.80$\times$ runtime.  The fixed gate recommends stopping at Scan24, and $K=3$ is not triggered.

\begin{table}[h]
\centering
\caption{\textbf{$K=1$ versus co-located $K=2$ on Scan24} at 40k.}
\label{tab:k12}
\small
\setlength{\tabcolsep}{4.5pt}
\begin{tabular}{lrrr}
\toprule
$K$ & $\rho$ & PSNR$\uparrow$ & DTU$\downarrow$ \\
\midrule
1 & 0 & 27.6736 & 0.2789 \\
2 & 0 & 27.5913 & 0.2789 \\
1 & 0.10 & 27.7646 & 0.2843 \\
2 & 0.10 & 27.7500 & 0.2843 \\
1 & $\infty$ & 28.0262 & 0.5108 \\
2 & $\infty$ & 28.0663 & 0.4788 \\
\bottomrule
\end{tabular}
\end{table}

\subsection{All-49-view Scan24 diagnostics}
\label{app:all49}
Regenerating MonoMVSNet geometry from all views increases the anchor count from 2,397,573 to 2,620,488 ($+9.30\%$).  The raw-anchor panel of Table~\ref{tab:all49surface} shows that official point-cloud error improves from 0.2789 to 0.2719 mm because completeness improves more than accuracy degrades.  The downstream surface, however, is worse than the train-42-anchor control under identical all-49 RGB training.

\begin{table*}[h]
\centering
\caption{\textbf{Scan24 all-view diagnostic.}  Panel (a) scores the raw anchor providers; panel (b) decomposes the downstream favorable-protocol surface.  No-ICP rows are primary within this contextual analysis.  ICP rows use a transparent rigid GT-assisted transform and are not held-out evaluations.}
\label{tab:all49surface}
\small
\setlength{\tabcolsep}{5.2pt}
\textbf{(a) Raw anchor-provider evaluation}\\[2pt]
\begin{tabular}{lrrr}
\toprule
Geometry views & Accuracy & Completeness & Overall \\
\midrule
42 & \textbf{0.2594} & 0.2983 & 0.2789 \\
49 & 0.2663 & \textbf{0.2774} & \textbf{0.2719} \\
\bottomrule
\end{tabular}

\vspace{5pt}
\textbf{(b) Favorable-protocol surface decomposition}\\[2pt]
\begin{tabular}{lllrrr}
\toprule
RGB train & Anchor provider & Extraction/alignment & Accuracy & Completeness & Overall \\
\midrule
42 & train42 & Common 42-view TSDF, post50 & 0.5422 & 0.4295 & 0.4858 \\
42 & train42 & Favorable all49, no ICP & 0.4914 & 0.4224 & 0.4569 \\
42 & train42 & Favorable all49, contextual ICP & 0.4651 & 0.3960 & 0.4306 \\
49 & train42 & Favorable all49, no ICP & \textbf{0.4558} & 0.4140 & \textbf{0.4349} \\
49 & all49 & Favorable all49, no ICP & 0.4826 & \textbf{0.4000} & 0.4413 \\
49 & train42 & Favorable all49, contextual ICP & \textbf{0.4279} & \textbf{0.3611} & \textbf{0.3945} \\
49 & all49 & Favorable all49, contextual ICP & 0.4735 & 0.3663 & 0.4199 \\
\bottomrule
\end{tabular}
\end{table*}

All-49-anchor training reaches 33.502 dB in-sample PSNR, compared with 33.059 dB for the train-42-anchor/all-49-RGB control, yet no-ICP surface error increases by 1.49\%.  Contextual reported PGSR Scan24 values (0.36 mm without ICP and 0.33 mm with its code-v1 ICP) remain lower, but they are not the causal comparison because the methods and unpublished alignment details differ.

\subsection{External locked-anchor transfers}
\label{app:externaltransfer}

\paragraph{Tanks and Temples.}
Table~\ref{tab:tnttransfer} contains every validator-passing scene.  Its RGB metric
averages every fitted image in a scene; it is neither held-out NVS nor the same
sampling rule as published PGSR training-view values.  PGSR reports
29.20/26.81/23.48/26.48/27.72/26.66 dB for
Barn/Caterpillar/Courthouse/Ignatius/Meetingroom/Truck (26.73 mean), while its
released training evaluator samples five fixed training cameras.  We therefore
provide those numbers only as external context and do not subtract them from
our all-view means.

\begin{table*}[h]
\centering
\caption{\textbf{Tanks and Temples NoBirth transfer.}  (a) PSNR/SSIM average
all fitted RGB views; the 100k endpoint is primary and 80k is a scheduled
secondary checkpoint.  (b) Official-threshold geometry scores evaluate only
the bitwise-fixed \texttt{trusted\_anchors\_fixed.ply} subset. P/R/F are
percentages; each macro is the unweighted mean of that metric across scenes.
Only validator-passing runs enter either macro mean.}
\label{tab:tnttransfer}
\label{tab:tntgeometry}
\begin{minipage}[t]{0.57\textwidth}
\centering
\textbf{(a) All-view RGB reconstruction}\par\smallskip
\resizebox{\linewidth}{!}{%
\begin{tabular}{lrrrrr}
\toprule
Scene & Fit views & 80k PSNR & 80k SSIM & 100k PSNR & 100k SSIM \\
\midrule
Barn & 410 & 26.1030 & 0.8244 & 25.8175 & 0.8249 \\
Ignatius & 263 & 22.5936 & 0.7150 & 22.8650 & 0.7173 \\
Meetingroom & 371 & 26.5187 & 0.8761 & 26.6101 & 0.8777 \\
Truck & 251 & 23.8114 & 0.8320 & 23.8552 & 0.8333 \\
\midrule
Macro mean & 1,295 & 24.7567 & 0.8119 & 24.7870 & 0.8133 \\
\bottomrule
\end{tabular}
}
\end{minipage}\hfill
\begin{minipage}[t]{0.40\textwidth}
\centering
\textbf{(b) Locked-anchor support geometry}\par\smallskip
\resizebox{\linewidth}{!}{%
\begin{tabular}{lrrrr}
\toprule
Scene & $\tau$ & Prec.$\uparrow$ & Rec.$\uparrow$ & F$\uparrow$ \\
\midrule
Barn        & 0.010 & 44.93 &  6.96 & 12.05 \\
Ignatius    & 0.003 & 73.98 &  1.82 &  3.56 \\
Meetingroom & 0.010 & 39.04 & 20.12 & 26.55 \\
Truck       & 0.005 & 44.48 & 20.34 & 27.91 \\
\midrule
Macro mean  & --    & 50.61 & 12.31 & 17.52 \\
\bottomrule
\end{tabular}
}
\end{minipage}
\end{table*}

Table~\ref{tab:tntgeometry} evaluates the bitwise-fixed foreground anchors, excluding
the free-background population, against the public training-set geometry.  Scene-macro precision and recall are 50.61\% and 12.31\%;
the mean of the four scene F-scores is 17.52\%. Initial and final locked
centers are identical, so these values measure the retained MVS input support.
Their limited recall exposes incomplete surface coverage; they do not measure
a geometry improvement from training or score the full mixed Gaussian union.

Evaluation follows the official crop, trajectory-alignment, ICP, and
bidirectional nearest-neighbor protocol.  For Open3D 0.19 compatibility, the
Truck run uses RANSAC confidence 0.999 with a maximum of 100,000 iterations and replaces the legacy point-distance calls with exact Euclidean
nearest-neighbor queries from SciPy \texttt{cKDTree}; a brute-force synthetic
preflight gives zero maximum absolute discrepancy.  All 291,631 evaluated Truck
anchor queries are finite.  Thirteen of 1,488,999 preprocessed ground-truth
queries are non-finite and are conservatively assigned infinite distance; this
is below 0.001\% of the recall denominator and does not change the printed
four-decimal metrics.

Courthouse completes 100k image optimization but fails the fixed
\texttt{densification\_executed} check: all 199 topology events create zero
clones and splits, and the free population stays at its 62,493-point seed.
Its measured 19.7209 dB/0.7777 SSIM is retained as a failure diagnostic and is
excluded from Table~\ref{tab:tnttransfer}.  Caterpillar has no completed run and
is not reported.

\paragraph{Mip-NeRF 360.}
Table~\ref{tab:miptransfer} reports the eight completed runs.  RGB
hold-out is exact, but complete-scene dense COLMAP uses held-out cameras;
consequently these are transductive geometry-assisted rendering metrics.  They
must not be placed in a strict RGB-only NVS leaderboard.  The 100k macro is
24.1579 dB/0.7434 SSIM, while the scheduled 80k macro is 0.1346 dB and 0.0016
SSIM higher.  Six of eight scenes decline slightly in PSNR after 80k, so the
fixed 100k endpoint avoids retrospective checkpoint selection.

\begin{table*}[h]
\centering
\caption{\textbf{Mip-NeRF 360 DenseCOLMAP NoBirth transfer.}  Every eighth registered RGB image is held out from photometric fitting; full-scene transductive geometry is shared by fitting and evaluation.}
\label{tab:miptransfer}
\small
\setlength{\tabcolsep}{4.5pt}
\begin{tabular}{lrrrrrr}
\toprule
Scene & Fit & Held & 80k PSNR & 80k SSIM & 100k PSNR & 100k SSIM \\
\midrule
Bicycle & 169 & 25 & 22.9622 & 0.6967 & 22.8356 & 0.6971 \\
Garden & 161 & 24 & 25.5497 & 0.8066 & 25.6317 & 0.8063 \\
Stump & 109 & 16 & 22.7356 & 0.6754 & 22.4308 & 0.6707 \\
Treehill & 123 & 18 & 21.1063 & 0.6017 & 20.9525 & 0.5992 \\
Flowers & 151 & 22 & 19.3548 & 0.5562 & 19.1703 & 0.5528 \\
Room & 272 & 39 & 27.8846 & 0.8831 & 27.5801 & 0.8833 \\
Counter & 210 & 30 & 27.4593 & 0.8807 & 27.5110 & 0.8790 \\
Bonsai & 255 & 37 & 27.2875 & 0.8589 & 27.1510 & 0.8585 \\
Kitchen & -- & -- & -- & -- & -- & -- \\
\midrule
Macro mean (8) & 1,450 & 211 & 24.2925 & 0.7449 & 24.1579 & 0.7434 \\
\bottomrule
\end{tabular}
\end{table*}

Kitchen is listed because Mip-NeRF 360 contains nine scenes, but no Kitchen run
was completed.  Across the
eight completed scenes, wall-clock time ranges from 5.86 to 13.88 hours and
peak GPU allocation from 8.04 to 20.31 GiB.  Each run reaches the 2.5M free
cap; the immutable foreground contains 1.30--2.19M centers.  All stored
before/after geometry fingerprints agree exactly.

\subsection{Additional held-out images and geometric error clouds}
\label{app:visuals}
\begin{figure*}[h]
\centering
\includegraphics[width=\textwidth]{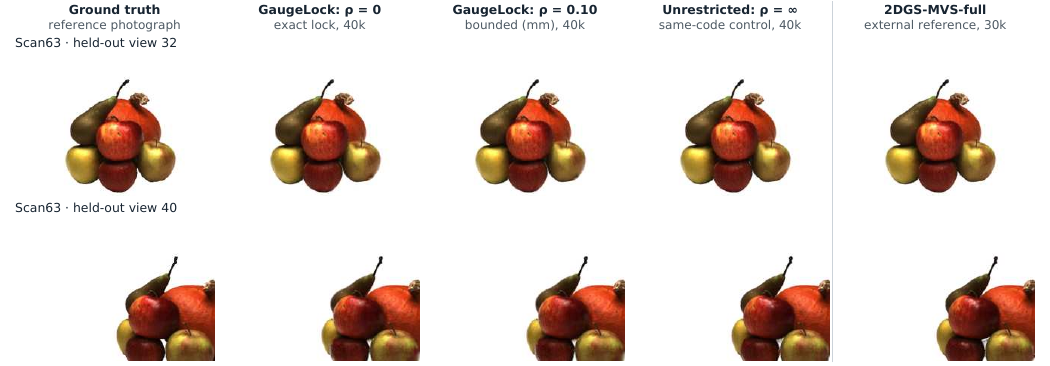}
\caption{\textbf{Additional held-out Scan63 images (views 32 and 40).} Columns are ground truth, exact lock, $\rho=0.10$ mm, unrestricted GaugeLock, and external 2DGS. All GaugeLock panels come from the main scratch-trained 40k, $\lambda_\alpha=0$ recipe. Pixel-identical ground truth across runs verifies camera matching; no image synthesis or enhancement is used.}
\label{fig:qualitative-two}
\end{figure*}

Figure~\ref{fig:qualitative-two} shows two additional held-out Scan63 cameras for the same verified endpoints as Fig.~\ref{fig:qualitative}. Full archived images are retained, including the original field of view at image boundaries. These panels illustrate view dependence without changing the split or the quantitative protocol.

\begin{figure*}[t]
\centering
\includegraphics[width=\textwidth]{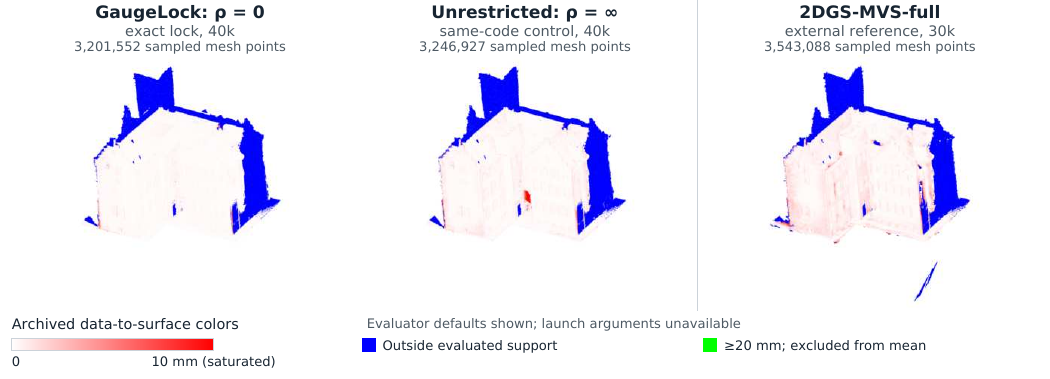}
\caption{\textbf{Archived Scan24 mesh-error point clouds.} The three panels retain the original evaluator RGB and use the same orthographic camera as the Scan24 mesh row in Fig.~\ref{fig:meshes}. White to red encodes evaluated reconstruction-to-reference distance; blue denotes unevaluated support, and green denotes excluded large distances. The legend's numeric thresholds are defaults from the archived evaluator source. These are visualizations of saved evaluation products, with no new fitting, filtering, or recoloring.}
\label{fig:errorclouds}
\end{figure*}

Figure~\ref{fig:errorclouds} displays the saved Scan24 reconstruction-to-reference error clouds for the common post50 meshes. These are sampled extracted surfaces, not the Gaussian center set. The stored accuracy means are 0.5422, 0.7173, and 1.0781 mm for locking, unrestricted GaugeLock, and external 2DGS. All archived points and colors are retained, subject only to ordinary display occlusion. Blue regions lie outside evaluated support and should not be interpreted as accurate geometry. The source evaluator defaults specify a 10 mm visualization saturation and a 20 mm distance exclusion; the archived evaluator invocation was unavailable, so the legend identifies these as defaults rather than independently verified run settings. We do not infer new distances or scores from quantized colors.

\section{Supplementary Controls and Diagnostic Protocols}
\label{app:controls}
This section details adaptive budgets, appearance-capacity extensions, and additional controls. Their evaluation scopes are specified separately from the primary same-code radius sweep.

\subsection{Uncertainty-adaptive budgets}
\label{sec:adaptive}
A hard global radius treats every anchor equally even when MVS evidence is heterogeneous.  We therefore test a train-only allocation that spends more motion where reconstruction evidence is weaker.  For anchor $i$, we recompute from raw pre-voxel observations the mean confidence across distinct reference views $\bar c_i$, the across-view confidence variance $v_i$, and the number of distinct supporting reference views $N_i$.  Let $F_c,F_v,F_N$ denote empirical mid-CDFs computed over the training-only anchor metadata.  We define
\begin{equation}
 u_i=\frac{1}{3}\left[(1-F_c(\bar c_i))+F_v(v_i)+(1-F_N(N_i))\right]
 \label{eq:uncertainty}
\end{equation}
and
\begin{equation}
 \rho_i=\rho_{\min}+(\rho_{\max}-\rho_{\min})u_i^{\gamma}.
 \label{eq:adaptive}
\end{equation}
For scan24 we specify $\rho_{\min}=0.02$ mm and $\rho_{\max}=0.25$ mm and choose $\gamma$ using MVS metadata only so that $N^{-1}\sum_i\rho_i=0.10$ mm.  This gives $\gamma=1.5611$ and an actual radius range of 0.0289--0.1887 mm.  A shuffled control applies the exact same radius multiset to a deterministic random permutation of anchors.  Held-out rendering and DTU geometry do not influence the mapping.

\subsection{Co-located appearance-capacity ablation}
As a secondary control, we also attach two co-located surfels per anchor.  They share center and normal but learn independent tangent scales, rotations, and SH coefficients.  Total optical depth $\beta_i=-\log(1-\alpha_i)$ is partitioned using $\bm\pi_i=\mathrm{softmax}(\bm\ell_i)$:
\begin{equation}
    \beta_{ik}=\pi_{ik}\beta_i,\qquad
    \alpha_{ik}=1-e^{-\beta_{ik}}.
    \label{eq:k2}
\end{equation}
This is an appearance-capacity ablation rather than the principal method.

\begin{figure}[t]
\centering
\includegraphics[width=\columnwidth]{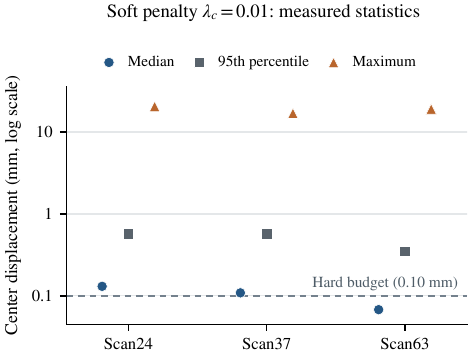}
\caption{\textbf{Small typical motion can coexist with large outliers.} Reported median, p95, and maximum displacement for the transferred soft-$\ell_2$ control ($\lambda_c=0.01$) on three DTU scenes. The dashed line is the 0.10 mm hard budget, not a measured hard-run maximum. These are summary statistics, not displacement distributions.}
\label{fig:softtails}
\end{figure}

\subsection{Additional evaluation protocols}
\paragraph{Appearance-capacity controls.}
We rerun scans 24, 37, and 63 with SH degree 3 for $\rho\in\{0,0.10,\infty\}$ at 40k, changing only SH capacity.  We also compare $K=1$ and $K=2$ co-located surfels on Scan24 for the same three radii at 40k.  The $K=2$ components share one movable center and normal per anchor, partition optical depth as in Eq.~\eqref{eq:k2}, and learn independent tangent shape and appearance.  A fixed extension gate requires either a substantial PSNR gain, at least 20\% unrestricted-geometry or drift reduction, or a changed ordering before expanding beyond Scan24.

\paragraph{All-49-view contextual diagnostics.}
On Scan24 only, we additionally train exact-lock GaugeLock with all 49 RGB views and compare the original train-42 MonoMVSNet anchors against anchors regenerated from all 49 views using the same checkpoint, confidence threshold, fusion logic, and 0.4 mm voxelization.  Surface extraction uses all 49 cameras and masks, median depth, an alpha threshold of 0.5, a 0.002 model-space TSDF voxel, and the largest connected component.  No-ICP evaluation is primary; rigid GT-assisted ICP is transparent contextual secondary and is not claimed to reproduce PGSR's unavailable ICP implementation.  Because every RGB image is used for training, this diagnostic has no held-out NVS claim and does not replace the 42/7 primary study.

\subsection{Mixed-population transfer implementation}
\paragraph{External mixed-population transfers.}
We separately stress-test exact foreground locking on the Tanks and Temples training set~\cite{knapitsch2017tanks} and Mip-NeRF 360~\cite{barron2022mipnerf360}.  These runs are not part of the DTU radius sweep.  Dense foreground centers are fixed bitwise, while appearance, opacity, scale, and rotation remain trainable.  A disjoint far-field population has trainable centers and background-only clone/split/prune events from steps 500--50k, subject to a 2.5M cap; residual finite-depth births are disabled.  Every scene trains for 100k steps and is accepted only if preparation, topology, checkpoint, population, and center-fingerprint validators pass.  Tanks and Temples uses MonoMVSNet geometry and evaluates every fitted RGB view, so it is training reconstruction with no held-out-NVS claim.  We additionally score each fixed foreground-anchor cloud against the public training-set geometry using the official scene crop, trajectory alignment, ICP refinement, and scene threshold ($\tau=0.010/0.003/0.010/0.005$ for Barn/Ignatius/Meetingroom/Truck).  Precision measures locked-anchor-to-ground-truth coverage within $\tau$, recall uses the reverse direction, and F-score is their harmonic mean.  This evaluates the certified anchor subset, not the unconstrained free-background union or an extracted surface.  Mip-NeRF 360 holds out every eighth registered RGB image from photometric fitting, but dense COLMAP geometry is reconstructed from the complete scene, including those cameras; its metric is therefore \emph{transductive geometry-assisted held-out rendering}, not strict NVS.  The fixed 100k endpoint is primary and the scheduled 80k checkpoint is secondary.

\paragraph{2DGS seed audit.}
Because an older Scan24 2DGS run had lower PSNR despite nearly identical support drift, we rerun the matched full-support baseline with seeds 0, 1, and 2.  This audit is used only to quantify external-baseline variability; the seven-scene table retains the original seed-0 protocol for consistency.

The earlier Scan24 sparse+density 2DGS control starts from 100k points and reaches 28.7689 dB / 0.94486 SSIM, 0.9254 mm center-support error and 0.6782 alpha IoU at 30k. Its changing topology prevents one-to-one drift measurement; it is an external rendering reference.

\subsection{Full seed-study results}
Table~\ref{tab:seedstudy} reports the per-scene means and sample standard deviations. The radius ordering holds in all nine tested scene-seed triplets.
\begin{table*}[t]
\centering
\caption{\textbf{Three-seed GaugeLock robustness study.} Mean$\pm$sample standard deviation over seeds 1--3.  Both PSNR and DTU support error follow $\rho=0\!\rightarrow\!0.10\!\rightarrow\!\infty$ in all $9/9$ individual scene-seed triplets.}
\label{tab:seedstudy}
\small
\setlength{\tabcolsep}{4.3pt}
\begin{tabular}{lcccccc}
\toprule
& \multicolumn{3}{c}{PSNR$\uparrow$ (dB)} & \multicolumn{3}{c}{DTU support error$\downarrow$ (mm)} \\
\cmidrule(lr){2-4}\cmidrule(lr){5-7}
Scan & $\rho=0$ & $\rho=0.10$ & $\rho=\infty$ & $\rho=0$ & $\rho=0.10$ & $\rho=\infty$ \\
\midrule
24 & $27.6671\!\pm\!0.0216$ & $27.7649\!\pm\!0.0011$ & $28.0541\!\pm\!0.0314$ & $0.2789\!\pm\!0.0000$ & $0.2843\!\pm\!0.0000$ & $0.5094\!\pm\!0.0014$ \\
37 & $26.7352\!\pm\!0.0407$ & $26.8038\!\pm\!0.0588$ & $26.9774\!\pm\!0.0415$ & $0.4093\!\pm\!0.0000$ & $0.4121\!\pm\!0.0001$ & $0.5756\!\pm\!0.0006$ \\
63 & $28.2905\!\pm\!0.0738$ & $28.4063\!\pm\!0.0671$ & $29.6175\!\pm\!0.0266$ & $0.3779\!\pm\!0.0000$ & $0.3816\!\pm\!0.0003$ & $0.6108\!\pm\!0.0045$ \\
\bottomrule
\end{tabular}
\end{table*}

\subsection{Shared-initialization 2DGS support drift}
\begin{figure}[t]
\centering
\includegraphics[width=\columnwidth]{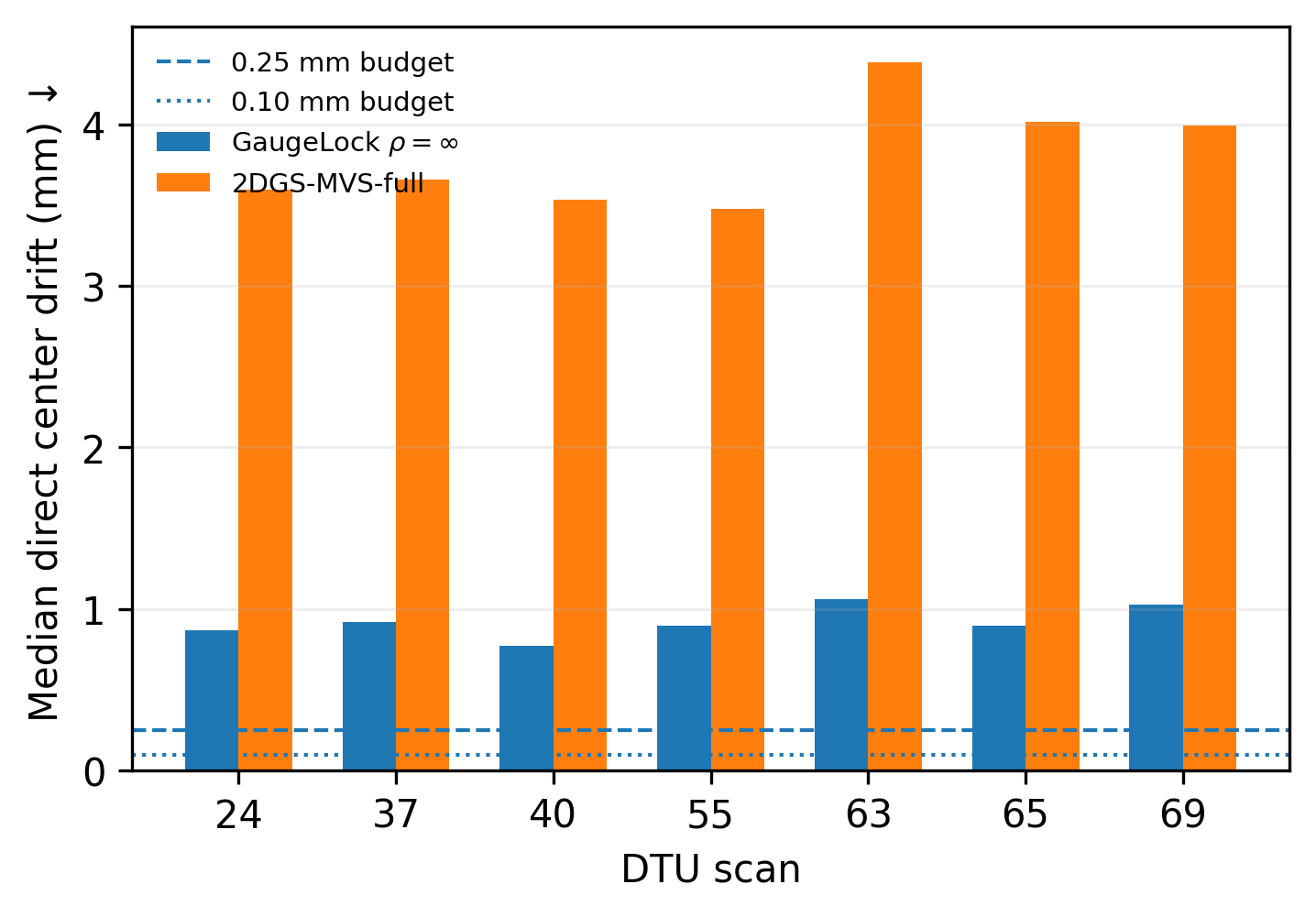}
\caption{\textbf{Direct center drift is consistently much larger for matched 2DGS.}  Bars show per-scene median displacement from the shared MVS initialization.  The horizontal lines mark GaugeLock's 0.10 and 0.25 mm hard contracts.}
\label{fig:multidrift}
\end{figure}

Table~\ref{tab:2dgsmulti} reports the seven-scene 2DGS-MVS-full baseline.  Its macro PSNR is 26.8650 dB, only 0.210 dB above exact-lock GaugeLock and 0.057 dB above the $0.25$ mm operating point, but its mean center-support error is 1.1698 mm.  This is $3.63\times$ the exact-lock mean and more than three times the $0.25$ mm GaugeLock mean.  Exact row identity shows that this difference is accompanied by large direct movement: the mean of per-scene median drift is 3.807 mm and the corresponding p95 mean is 9.283 mm.  Figure~\ref{fig:multidrift} shows that this millimeter-scale motion appears on every scene, not just scan24.

The comparison should be read carefully.  2DGS uses its own geometry-oriented losses and has a different 30k optimizer schedule; therefore it is not a compute-matched ablation of GaugeLock.  This comparison shows that even with the same MVS initialization, fixed topology, and no densification, standard photometric surfel optimization can substantially rewrite the primitive support.  A Scan24 seed audit gives $27.848\pm0.180$ dB PSNR, $3.590\pm0.007$ mm median drift, and $9.102\pm0.021$ mm p95 drift over seeds 0--2: RGB varies, but the multi-millimeter support movement is seed-stable.  An older $\sim27.30$ dB historical execution was not reproduced and is excluded.

\begin{table*}[t]
\centering
\caption{\textbf{Shared-initialization official 2DGS-MVS-full across the same seven scenes.}  All runs start from the same full MVS anchors as GaugeLock, use SH1, disable densification/pruning, and train for 30k iterations.  DTU evaluates center support, not a depth-fused mesh.}
\label{tab:2dgsmulti}
\small
\begin{tabular}{lrrrr}
\toprule
Scan & PSNR$\uparrow$ & DTU support err.$\downarrow$ (mm) & Median direct drift$\downarrow$ (mm) & p95 direct drift$\downarrow$ (mm) \\
\midrule
24 & 27.8922 & 1.0829 & 3.5934 & 9.0804 \\
37 & 26.0332 & 1.0114 & 3.6559 & 9.1519 \\
40 & 27.6432 & 1.0578 & 3.5348 & 8.1914 \\
55 & 27.5716 & 1.1400 & 3.4762 & 8.4232 \\
63 & 29.7681 & 1.4297 & 4.3837 & 10.9035 \\
65 & 26.0617 & 1.2452 & 4.0165 & 9.7368 \\
69 & 23.0852 & 1.2216 & 3.9907 & 9.4936 \\
\midrule
Mean & \textbf{26.8650} & \textbf{1.1698} & \textbf{3.8073} & \textbf{9.2830} \\
\bottomrule
\end{tabular}
\end{table*}

\subsection{Scan24 controls support a minimal main recipe}
\label{sec:alpha}
\paragraph{Long-horizon training.}
The initial 1.5k pilot substantially under-trained the exact-lock representation: at 40k, $\rho=0$ reaches 27.6736 dB without moving any center.  The unrestricted endpoint simultaneously improves in RGB and moves farther from the reference.  The distinction persists at the fixed 40k endpoint. This comparison reduces the concern raised by the short pilot without establishing convergence of every configuration.

\paragraph{Alpha loss.}
The paired Scan24 ablation supports omitting an alpha-loss term in the main recipe. Removing it improves SSIM in all four radius settings and PSNR in three of four, while support geometry is equal or slightly better. We therefore freeze $\lambda_\alpha=0$. Object masks still composite training/evaluation RGB to white and enter common TSDF extraction; this is not a mask-free pipeline.

\begin{table}[t]
\centering
\caption{\textbf{Effect of removing alpha loss on Scan24:} $\lambda_\alpha=0$ minus $0.05$ at 40k.  Positive PSNR/SSIM and negative DTU are favorable.}
\label{tab:alpha}
\resizebox{\columnwidth}{!}{%
\begin{tabular}{lrrrr}
\toprule
$\rho$ & $\Delta$PSNR & $\Delta$SSIM & $\Delta$Alpha IoU & $\Delta$DTU (mm) \\
\midrule
0 & +0.1909 & +0.00818 & -0.00108 & +0.0000 \\
0.10 & +0.0353 & +0.00382 & -0.00148 & -0.0004 \\
0.25 & -0.0173 & +0.00298 & -0.00169 & -0.0006 \\
$\infty$ & +0.0142 & +0.00022 & -0.00325 & -0.0473 \\
\bottomrule
\end{tabular}}
\end{table}

\paragraph{Adaptive allocation.}
At the same mean nominal 0.10 mm budget, adaptive allocation obtains 27.7588 dB / 0.2840 mm, while a deterministic shuffled assignment obtains 27.7522 dB / 0.2847 mm.  The $+0.0067$ dB / $-0.0007$ mm difference is too small to support a strong claim.  Adaptive also fails to Pareto-dominate the fixed 0.10 mm budget (27.7646 dB / 0.2843 mm).  We therefore keep the global radius as the principal method.

\paragraph{Appearance capacity.}
The full SH and $K=2$ results appear in Appendix~\ref{app:capacity}. SH3's mean paired PSNR change is $-1.116$ dB under the tested recipe. In the Scan24 $K=2$ pilot, only the unrestricted branch gains PSNR ($+0.040$ dB); no extension gate fires.

\onecolumn
\subsection{Bonsai selected renderings and anchor-derived mesh}
\label{app:bonsaivisuals}
Figure~\ref{fig:bonsai-featured} features the union of the two highest-PSNR and two highest-SSIM views among the six saved contact images. View~56 ranks first on both metrics in this set; views~112 and~288 rank second on PSNR and SSIM, respectively. The full 37-view result is 27.1510~dB / 0.8585 SSIM. All six saved views and every evaluated view's scores are retained on the following page.

\par\medskip
\noindent\begin{minipage}{\textwidth}
\centering
\includegraphics[width=\textwidth]{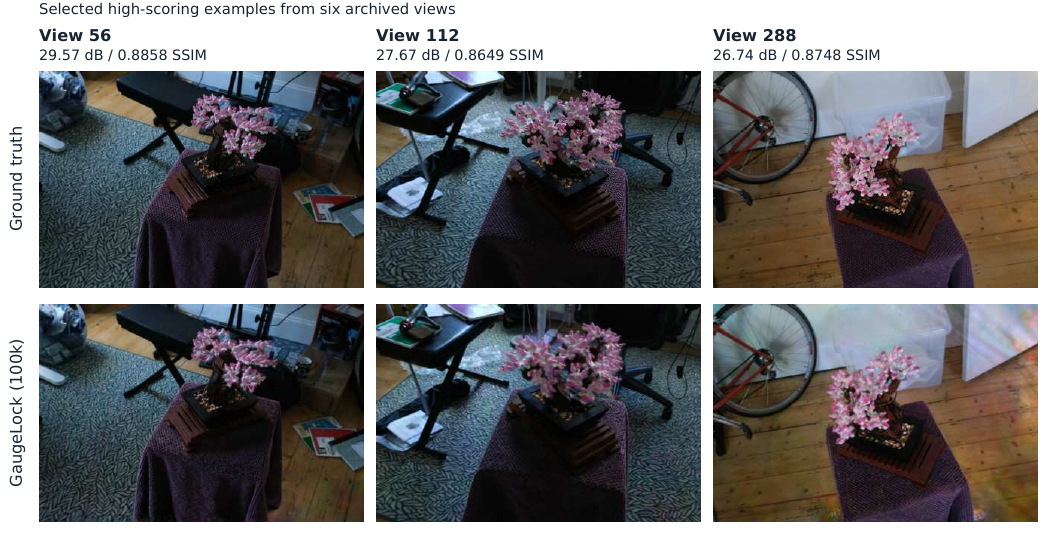}
\captionof{figure}{\textbf{Selected high-scoring Bonsai examples at 100k.} Columns show views 56, 112, and 288; rows show reference photographs and saved renderings. Selection uses the stored PSNR/SSIM within the six-view contact set, as specified above. The complete RGB field of view is preserved. Evaluation RGB is excluded from photometric fitting, while dense COLMAP geometry uses all 292 registered images: these are transductive geometry-assisted held-out renderings.}
\label{fig:bonsai-featured}
\end{minipage}

\par\medskip
\noindent\begin{minipage}{\textwidth}
\centering
\includegraphics[width=\textwidth]{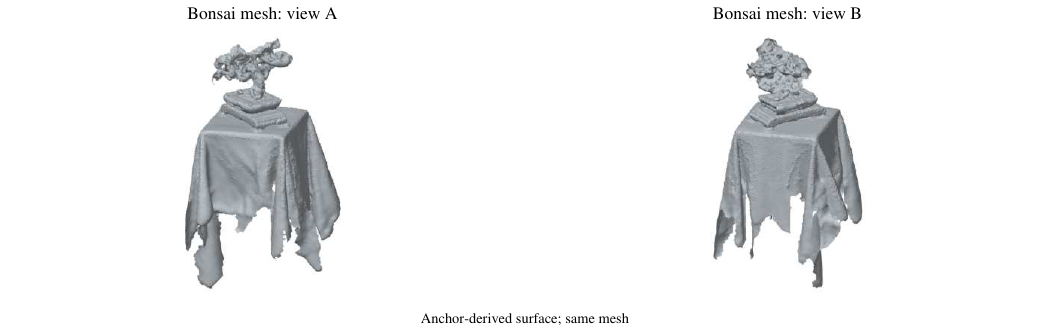}
\captionof{figure}{\textbf{Bonsai surface reconstructed from fixed anchors.} Two views of the same visualization mesh (155,863 vertices; 308,843 triangles). A documented spatial crop selects 47,666 of the 1,975,461 anchors around the bonsai, pot, and table. After consistent normal orientation ($k=30$), Open3D 0.19 Poisson reconstruction uses depth~9. Vertices below the first density percentile or more than 0.08931 model units from a crop point are removed. This is postprocessing of full-scene COLMAP support: the 2.5M free Gaussians are excluded, and no ground-truth mesh score or improvement due to training is claimed.}
\label{fig:bonsai-geometry}
\end{minipage}

\clearpage
\subsection{Bonsai full contact gallery and per-view scores}
\label{app:bonsaifull}
All six saved views are retained below, including the background failure in view~0. Their mean is 26.1286~dB / 0.8470 SSIM; Table~\ref{tab:bonsai-allviews} reports all 37 evaluated cameras.

\par\smallskip
\noindent\begin{minipage}{\textwidth}
\centering
\includegraphics[width=0.95\textwidth]{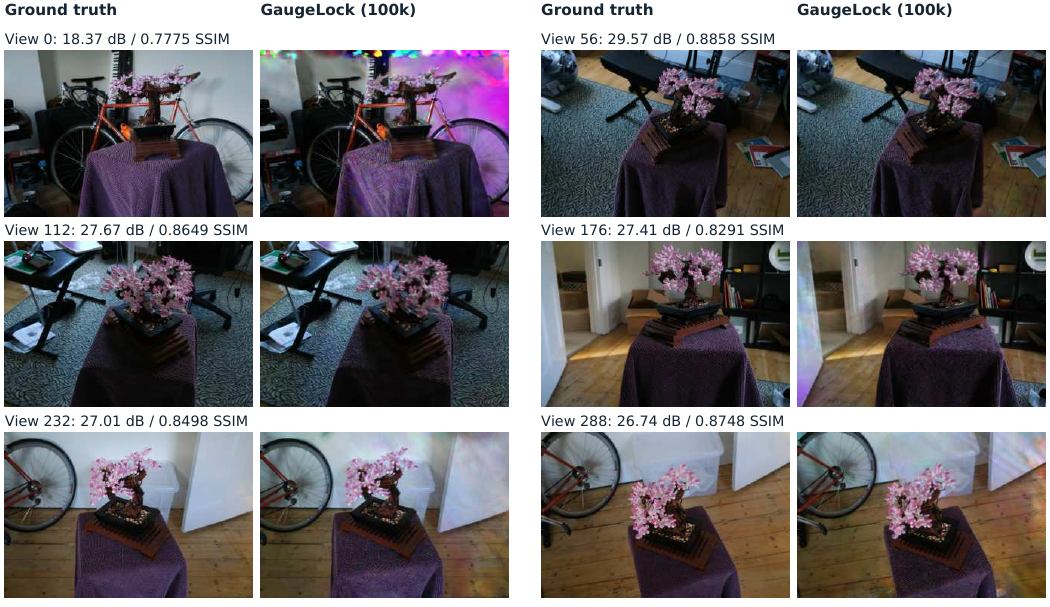}
\captionof{figure}{\textbf{All six archived Bonsai contact views.} Each pair compares reference RGB and the 100k render, with its stored per-view metrics. Full panels are extracted losslessly from the saved contact sheet; only sheet labels/gutters and the alpha column are omitted. No image content is retouched.}
\label{fig:bonsai-rgb}
\end{minipage}

\par\medskip
\noindent\begin{minipage}{\textwidth}
\centering
\captionof{table}{\textbf{All 37 Bonsai held-out cameras at 100k.} Stored PSNR/SSIM under full-scene geometry assistance. $\dagger$ marks the three featured views in Fig.~\ref{fig:bonsai-featured}; view~264 has the highest values over the complete evaluation.}
\label{tab:bonsai-allviews}
\small
\setlength{\tabcolsep}{14pt}
\renewcommand{\arraystretch}{0.94}
\begin{tabular}{rrr@{\hspace{36pt}}rrr}
\toprule
View & PSNR (dB) & SSIM & View & PSNR (dB) & SSIM \\
\midrule
0 & 18.3722 & 0.7775 & 152 & 27.2681 & 0.8378 \\
8 & 26.7410 & 0.8566 & 160 & 28.6410 & 0.8655 \\
16 & 27.6105 & 0.8763 & 168 & 27.2928 & 0.8529 \\
24 & 27.9138 & 0.8747 & 176 & 27.4108 & 0.8291 \\
32 & 28.5570 & 0.8771 & 184 & 26.3205 & 0.8300 \\
40 & 28.8098 & 0.8705 & 192 & 28.6036 & 0.8750 \\
48 & 27.4953 & 0.8656 & 200 & 25.5321 & 0.8514 \\
56$^{\dagger}$ & 29.5693 & 0.8858 & 208 & 28.1617 & 0.8616 \\
64 & 28.6941 & 0.8841 & 216 & 27.6453 & 0.8607 \\
72 & 25.4399 & 0.8477 & 224 & 23.5536 & 0.8313 \\
80 & 26.9145 & 0.8546 & 232 & 27.0124 & 0.8498 \\
88 & 27.1979 & 0.8626 & 240 & 28.8535 & 0.8834 \\
96 & 25.2988 & 0.8561 & 248 & 28.9760 & 0.8605 \\
104 & 27.2498 & 0.8708 & 256 & 29.2614 & 0.8671 \\
112$^{\dagger}$ & 27.6698 & 0.8649 & 264 & 30.3628 & 0.8986 \\
120 & 25.3906 & 0.8582 & 272 & 25.5841 & 0.8452 \\
128 & 27.1390 & 0.8609 & 280 & 27.9480 & 0.8656 \\
136 & 26.2447 & 0.8382 & 288$^{\dagger}$ & 26.7368 & 0.8748 \\
144 & 27.1156 & 0.8418 &  & &  \\
\bottomrule
\end{tabular}
\end{minipage}

\clearpage
\subsection{Additional common-mesh comparison: Scan37}
\label{app:scan37meshes}
Figure~\ref{fig:scan37meshes} extends the Scan24/63 comparison to another scene in the existing seven-scene cohort. The meshes and extraction records match the archived results in Table~\ref{tab:commonmeshfull}; no new training, surface extraction, or ground-truth scoring is performed for this display.

\par\medskip
\noindent\begin{minipage}{\textwidth}
\centering
\includegraphics[width=\textwidth]{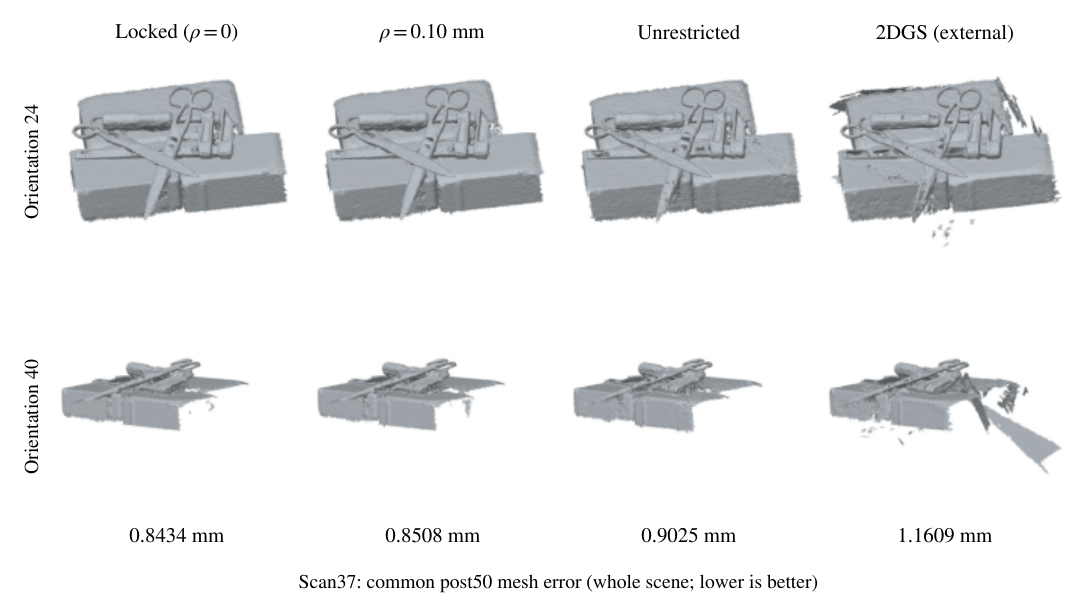}
\captionof{figure}{\textbf{Scan37 common post50 meshes from two orientations.} Columns show exact locking, the $0.10$ mm budget, unrestricted GaugeLock, and external 2DGS. Rows use the rotations of archived cameras 24 and 40 for orthographic display; within each row, all methods share the same camera, scale, union-bounds viewport, material, and lighting. All original mesh vertices and triangles are retained, with no display-time smoothing, hole filling, or component removal. The displayed errors describe the whole evaluated mesh, not individual views. Camera orientations are used only for visualization: held-out views did not enter surface fusion.}
\label{fig:scan37meshes}
\end{minipage}

\par\medskip
\noindent\begin{minipage}{\textwidth}
\centering
\captionof{table}{\textbf{Archived Scan37 common-mesh errors (mm; lower is better).} The overall value is the average of the two stored directional means. Values are read from the saved evaluation records.}
\label{tab:scan37mesh-directions}
\small
\setlength{\tabcolsep}{12pt}
\renewcommand{\arraystretch}{1.12}
\begin{tabular}{lrrr}
\toprule
Method & Reconstruction $\to$ GT & GT $\to$ reconstruction & Overall \\
\midrule
Locked ($\rho=0$) & 1.0169 & 0.6699 & 0.8434 \\
$\rho=0.10$ mm & 1.0268 & 0.6748 & 0.8508 \\
Unrestricted & 1.0897 & 0.7153 & 0.9025 \\
2DGS (external) & 1.5401 & 0.7816 & 1.1609 \\
\bottomrule
\end{tabular}
\end{minipage}

\par\medskip
\noindent\textbf{Shared extraction, distinct training recipes.}
All four meshes use median rendered depth from the same 42 training cameras, training-object masks, no rendered-alpha threshold, and the same bounded TSDF settings (resolution 1024; voxel size 1.1872 mm), followed by retention of the 50 largest triangle components. The GaugeLock branches use 40k steps with seed 1; the external 2DGS reference uses 30k with seed 0. A shared surface extractor does not imply identical training budgets. The displayed ordering is an empirical Scan37 result and does not turn the center-displacement bound into a surface-quality guarantee.

\clearpage
\subsection{Expanded scene results: rendering and preserved geometry}
\label{app:transfer-expanded}
We extend the qualitative evidence to the eight completed Mip-NeRF 360 scenes and four validator-passing Tanks and Temples scenes in Tables~\ref{tab:miptransfer} and~\ref{tab:tnttransfer}. The images are archived 100k outputs; the point-cloud figures display saved fixed anchors. This section adds visual coverage and descriptive summaries of existing per-view scores, with no additional model training or benchmark reevaluation.

Room and Counter have the highest scene-average PSNR and SSIM among the eight reported Mip-NeRF 360 scenes. Meetingroom leads both metrics among the four accepted TnT scenes. Figure~\ref{fig:transfer-featured} highlights these scenes, selecting the highest-PSNR view within each scene's six saved contact images. This selection is restricted to available images and does not identify the best view over the full evaluation. Complete six-contact galleries follow, including weaker views.

\par\medskip
\noindent\begin{minipage}{\textwidth}
\centering
\includegraphics[width=\textwidth]{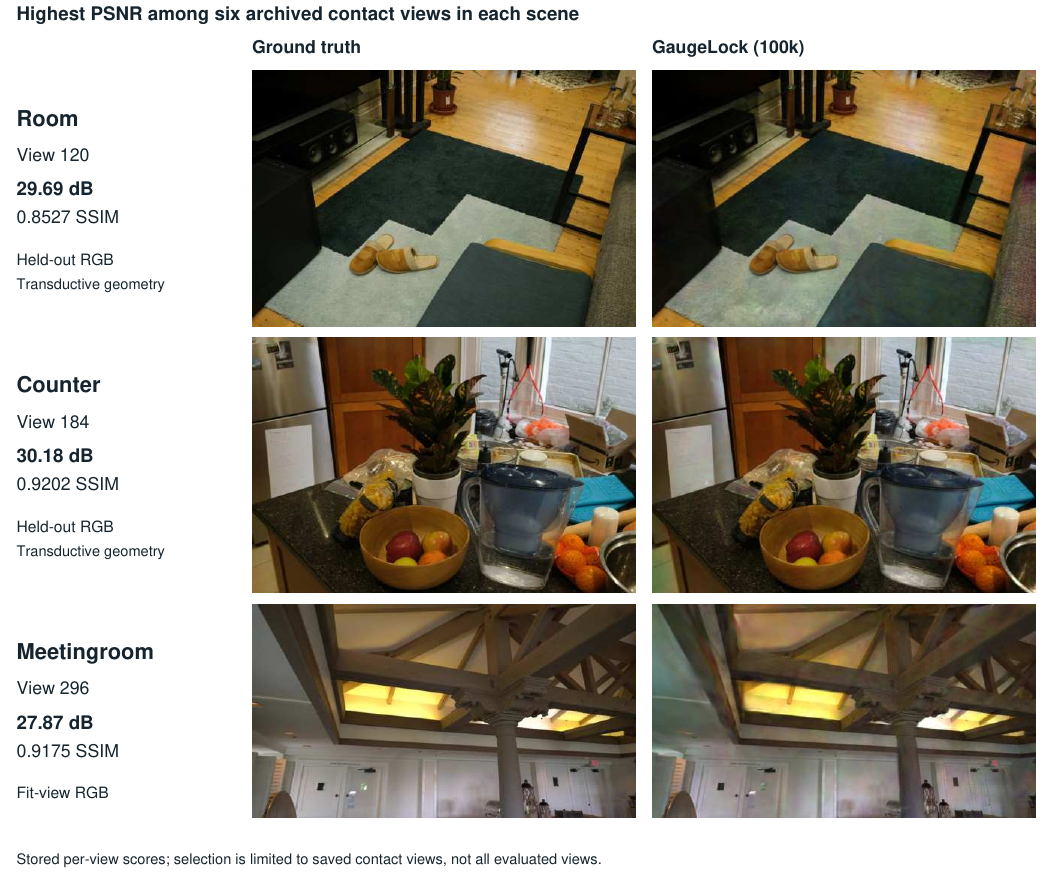}
\captionof{figure}{\textbf{Selected archived renderings across two transfer datasets.} Each row compares the full reference photograph with its saved 100k rendering, with archived per-view PSNR/SSIM. Room and Counter use held-out RGB with full-scene COLMAP geometry assistance. Meetingroom uses fitted-view reconstruction. Selection follows the available-image rule above; the two evaluation scopes are not pooled or presented as a strict NVS comparison.}
\label{fig:transfer-featured}
\end{minipage}

\clearpage
\subsection{Variation across every evaluated view}
\label{app:transfer-view-statistics}
Table~\ref{tab:transfer-view-statistics} summarizes all 211 held-out Mip-NeRF 360 views and all 1,295 fitted TnT views, rather than only the displayed contacts. Each scene's means recomputed from these stored rows agree with its archived aggregate PSNR and SSIM. The complete per-view values accompany the source material.

\par\medskip
\noindent\begin{minipage}{\textwidth}
\centering
\captionof{table}{\textbf{View-level score variation at the fixed 100k endpoint.} P10, median, and P90 are empirical quantiles of the stored per-view scores, calculated separately for PSNR and SSIM using linear interpolation. They describe variation across cameras, not confidence intervals or variability across training seeds. Higher is better. Evaluation protocols remain separated by dataset.}
\label{tab:transfer-view-statistics}
\small
\setlength{\tabcolsep}{7pt}
\renewcommand{\arraystretch}{1.13}
\begin{tabular}{lrrrrrrr}
\toprule
& & \multicolumn{3}{c}{PSNR (dB)} & \multicolumn{3}{c}{SSIM} \\
\cmidrule(lr){3-5}\cmidrule(lr){6-8}
Scene & Views & P10 & Median & P90 & P10 & Median & P90 \\
\midrule
\multicolumn{8}{l}{\textbf{Mip-NeRF 360} (held-out RGB; transductive geometry)} \\
Bicycle & 25 & 19.48 & 23.47 & 25.19 & 0.5669 & 0.7310 & 0.7689 \\
Garden & 24 & 22.54 & 26.32 & 27.68 & 0.7463 & 0.8101 & 0.8536 \\
Stump & 16 & 18.07 & 22.83 & 25.86 & 0.5373 & 0.6797 & 0.7717 \\
Treehill & 18 & 15.90 & 21.79 & 24.61 & 0.4214 & 0.6573 & 0.7258 \\
Flowers & 22 & 16.90 & 19.50 & 20.46 & 0.4659 & 0.5536 & 0.6442 \\
Room & 39 & 21.61 & 29.00 & 31.09 & 0.8490 & 0.8908 & 0.9183 \\
Counter & 30 & 25.03 & 27.77 & 29.80 & 0.8494 & 0.8821 & 0.9105 \\
Bonsai & 37 & 25.42 & 27.29 & 28.90 & 0.8352 & 0.8609 & 0.8796 \\
\midrule
\multicolumn{8}{l}{\textbf{Tanks and Temples} (all fitted RGB views)} \\
Barn & 410 & 23.93 & 25.78 & 27.72 & 0.7675 & 0.8277 & 0.8799 \\
Ignatius & 263 & 21.16 & 23.01 & 24.30 & 0.6637 & 0.7204 & 0.7646 \\
Meetingroom & 371 & 24.77 & 26.70 & 28.52 & 0.8519 & 0.8790 & 0.9043 \\
Truck & 251 & 22.30 & 23.97 & 25.34 & 0.8033 & 0.8345 & 0.8634 \\
\bottomrule
\end{tabular}

\end{minipage}

\par\medskip
The scene means conceal substantial camera dependence. For Room, PSNR spans 21.61--31.09~dB between the 10th and 90th percentiles despite its leading mean. Treehill spans 15.90--24.61~dB under the same quantile summary. The complete contact galleries retain these differences in visual coverage rather than restricting every scene to its most favorable stored view. These results also retain the fixed 100k endpoint; the scheduled 80k checkpoints are not substituted on a scene-by-scene basis.

\paragraph{Reading the geometry displays.}
The subsequent geometry figures display the original fixed-anchor coordinates and RGB. Full views frame the entire supplied point set, subject to ordinary occlusion. Any complementary detail viewport is explicitly labeled and changes display framing only. These clouds exclude the free far-field population and do not show an extracted learned surface. The existing Bonsai mesh in Fig.~\ref{fig:bonsai-geometry} remains a separately documented, qualitative reconstruction from anchors. Point counts and camera settings are recorded in the figure provenance. Appendix~\ref{app:additional-anchor-meshes} adds separately documented meshes from Room, Counter, and Truck anchor crops.

\paragraph{Coverage of incomplete and failed runs.}
Courthouse's saved renderings are retained separately as a failed-validation diagnostic and remain excluded from accepted aggregates. Kitchen and Caterpillar have no completed runs and are not reported. Barn's images are available, but its fixed-anchor PLY is not among its archived outputs, so Barn has no point-cloud display.

\clearpage

\subsection{Mip-NeRF 360 contact gallery: Room and Counter}

\label{app:mip-gallery-1}

\par\smallskip
\noindent\begin{minipage}{\textwidth}
\centering
\includegraphics[width=0.98\textwidth]{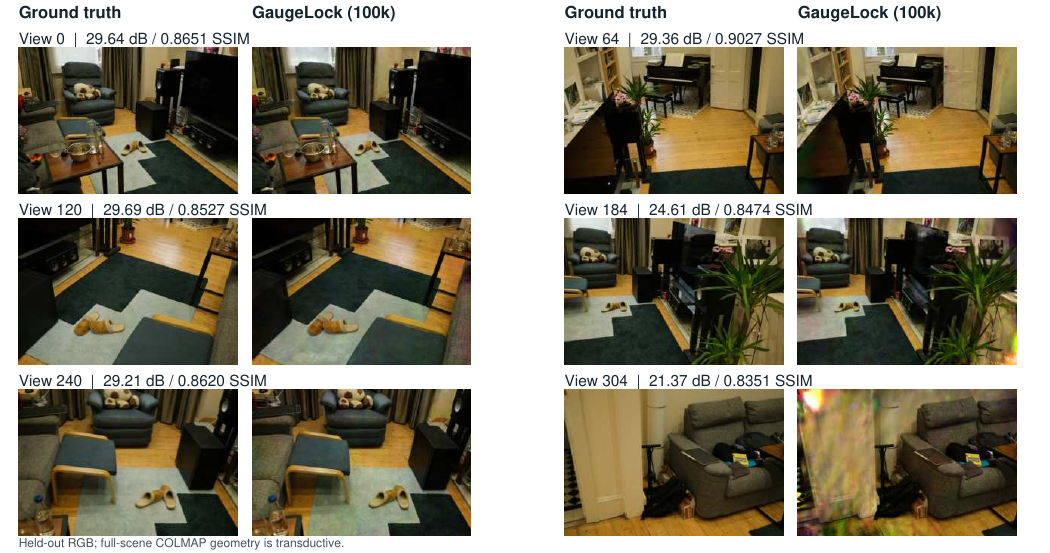}
\captionof{figure}{\textbf{Room: all six saved 100k contact views.} Reference/render pairs retain the full RGB field of view and their stored per-view scores. RGB is held out from fitting; full-scene geometry is transductive.}
\label{fig:mip-gallery-room}
\end{minipage}
\par\medskip

\par\smallskip
\noindent\begin{minipage}{\textwidth}
\centering
\includegraphics[width=0.98\textwidth]{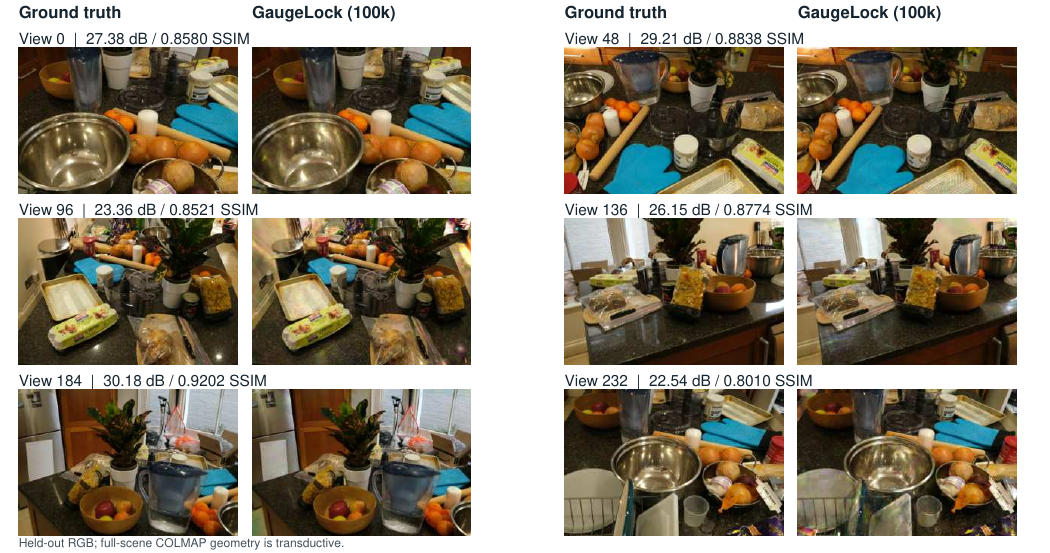}
\captionof{figure}{\textbf{Counter: all six saved 100k contact views.} Reference/render pairs retain the full RGB field of view and their stored per-view scores. RGB is held out from fitting; full-scene geometry is transductive.}
\label{fig:mip-gallery-counter}
\end{minipage}
\par\medskip

\clearpage

\subsection{Mip-NeRF 360 contact gallery: Bonsai and Flowers}

\label{app:mip-gallery-2}

\par\smallskip
\noindent\begin{minipage}{\textwidth}
\centering
\includegraphics[width=0.98\textwidth]{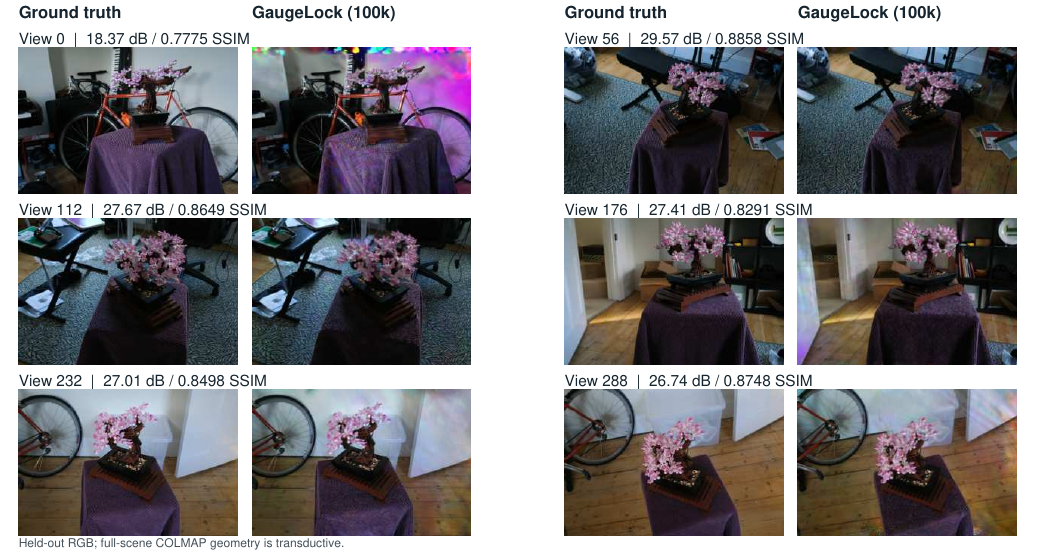}
\captionof{figure}{\textbf{Bonsai: all six saved 100k contact views.} Reference/render pairs retain the full RGB field of view and their stored per-view scores. RGB is held out from fitting; full-scene geometry is transductive.}
\label{fig:mip-gallery-bonsai}
\end{minipage}
\par\medskip

\par\smallskip
\noindent\begin{minipage}{\textwidth}
\centering
\includegraphics[width=0.98\textwidth]{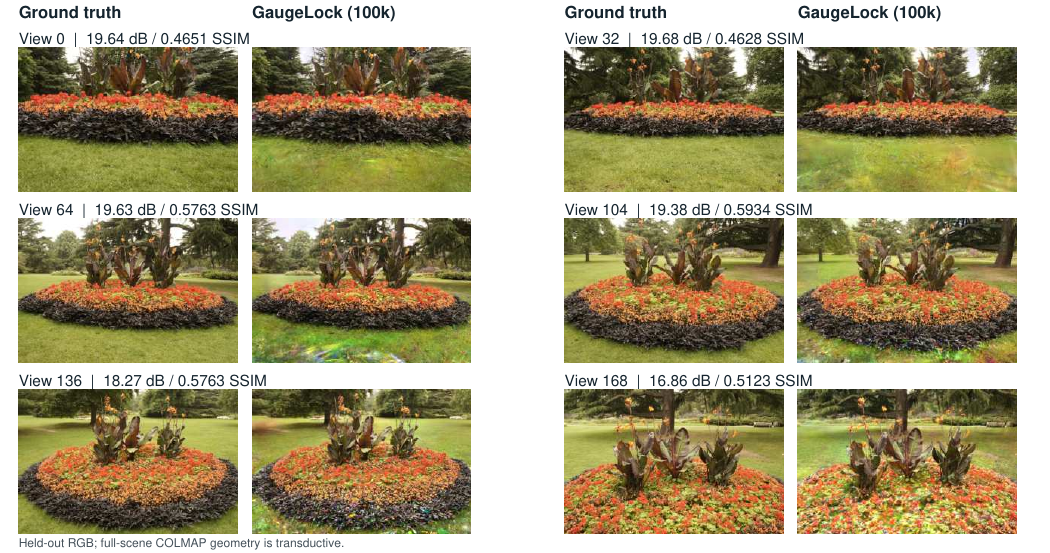}
\captionof{figure}{\textbf{Flowers: all six saved 100k contact views.} Reference/render pairs retain the full RGB field of view and their stored per-view scores. RGB is held out from fitting; full-scene geometry is transductive.}
\label{fig:mip-gallery-flowers}
\end{minipage}
\par\medskip

\clearpage

\subsection{Mip-NeRF 360 contact gallery: Garden and Bicycle}

\label{app:mip-gallery-3}

\par\smallskip
\noindent\begin{minipage}{\textwidth}
\centering
\includegraphics[width=0.98\textwidth]{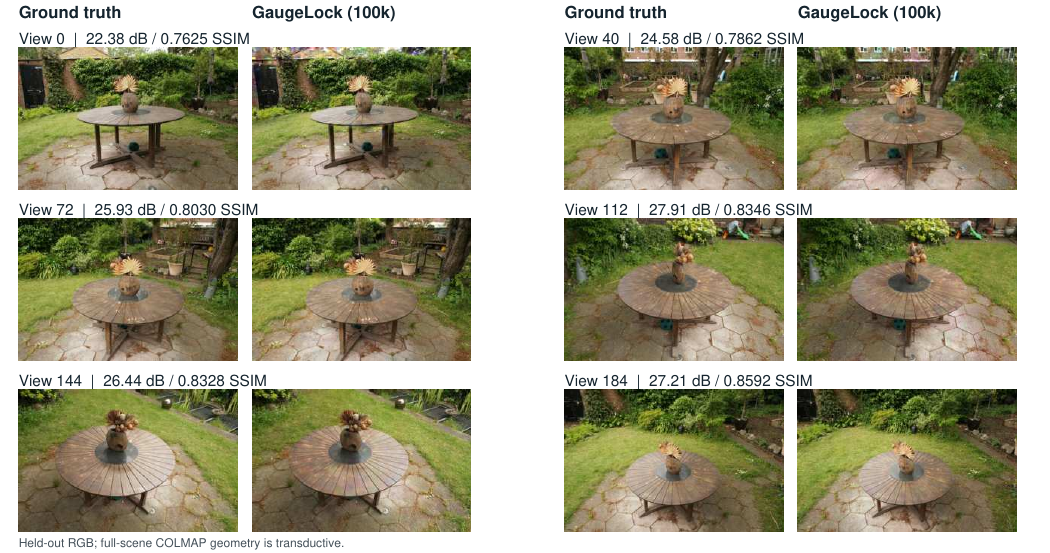}
\captionof{figure}{\textbf{Garden: all six saved 100k contact views.} Reference/render pairs retain the full RGB field of view and their stored per-view scores. RGB is held out from fitting; full-scene geometry is transductive.}
\label{fig:mip-gallery-garden}
\end{minipage}
\par\medskip

\par\smallskip
\noindent\begin{minipage}{\textwidth}
\centering
\includegraphics[width=0.98\textwidth]{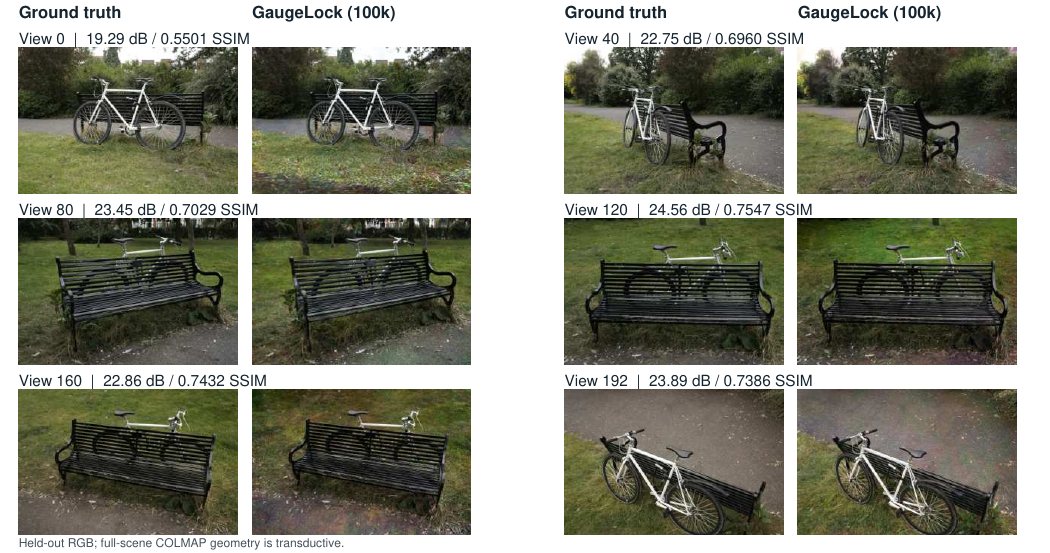}
\captionof{figure}{\textbf{Bicycle: all six saved 100k contact views.} Reference/render pairs retain the full RGB field of view and their stored per-view scores. RGB is held out from fitting; full-scene geometry is transductive.}
\label{fig:mip-gallery-bicycle}
\end{minipage}
\par\medskip

\clearpage

\subsection{Mip-NeRF 360 contact gallery: Stump and Treehill}

\label{app:mip-gallery-4}

\par\smallskip
\noindent\begin{minipage}{\textwidth}
\centering
\includegraphics[width=0.98\textwidth]{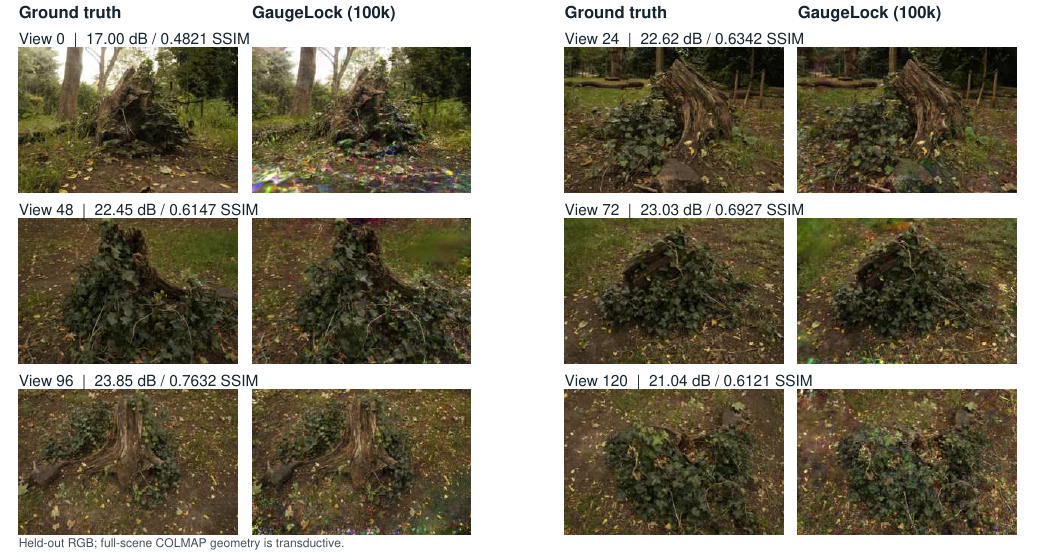}
\captionof{figure}{\textbf{Stump: all six saved 100k contact views.} Reference/render pairs retain the full RGB field of view and their stored per-view scores. RGB is held out from fitting; full-scene geometry is transductive.}
\label{fig:mip-gallery-stump}
\end{minipage}
\par\medskip

\par\smallskip
\noindent\begin{minipage}{\textwidth}
\centering
\includegraphics[width=0.98\textwidth]{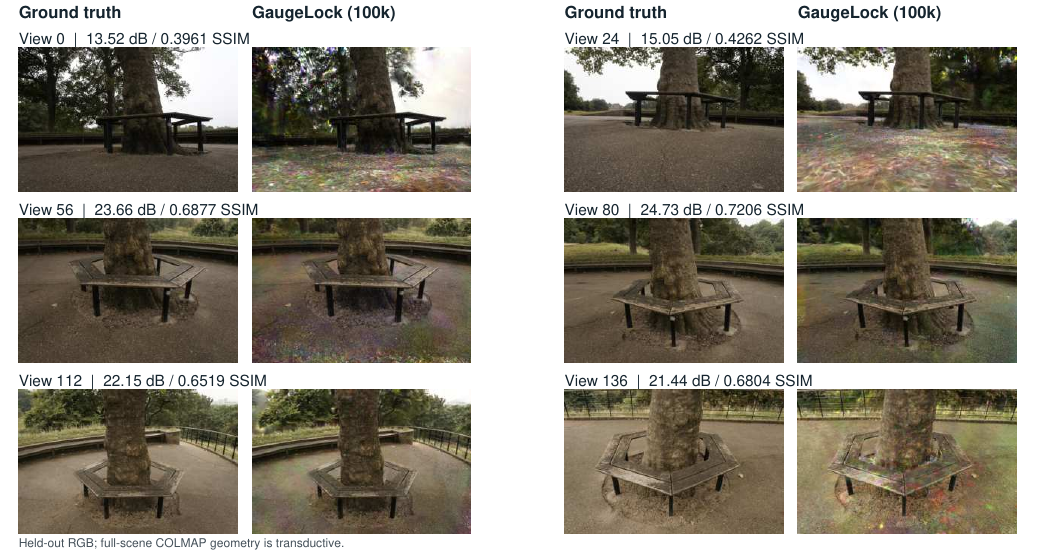}
\captionof{figure}{\textbf{Treehill: all six saved 100k contact views.} Reference/render pairs retain the full RGB field of view and their stored per-view scores. RGB is held out from fitting; full-scene geometry is transductive.}
\label{fig:mip-gallery-treehill}
\end{minipage}
\par\medskip

\clearpage

\subsection{Tanks and Temples contact gallery: Meetingroom and Truck}

\label{app:tnt-gallery-1}

\par\smallskip
\noindent\begin{minipage}{\textwidth}
\centering
\includegraphics[width=0.98\textwidth]{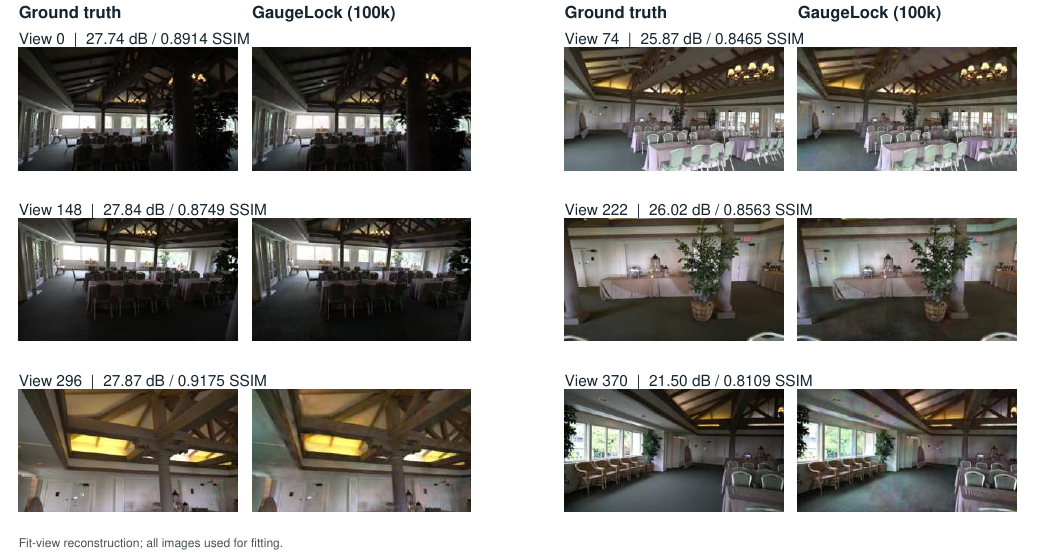}
\captionof{figure}{\textbf{Meetingroom: all six saved 100k contact views.} These full-field reference/render pairs are fitted-view reconstruction examples from an accepted run. Scores are stored per-view PSNR/SSIM, with no held-out NVS claim.}
\label{fig:tnt-gallery-meetingroom}
\end{minipage}
\par\medskip

\par\smallskip
\noindent\begin{minipage}{\textwidth}
\centering
\includegraphics[width=0.98\textwidth]{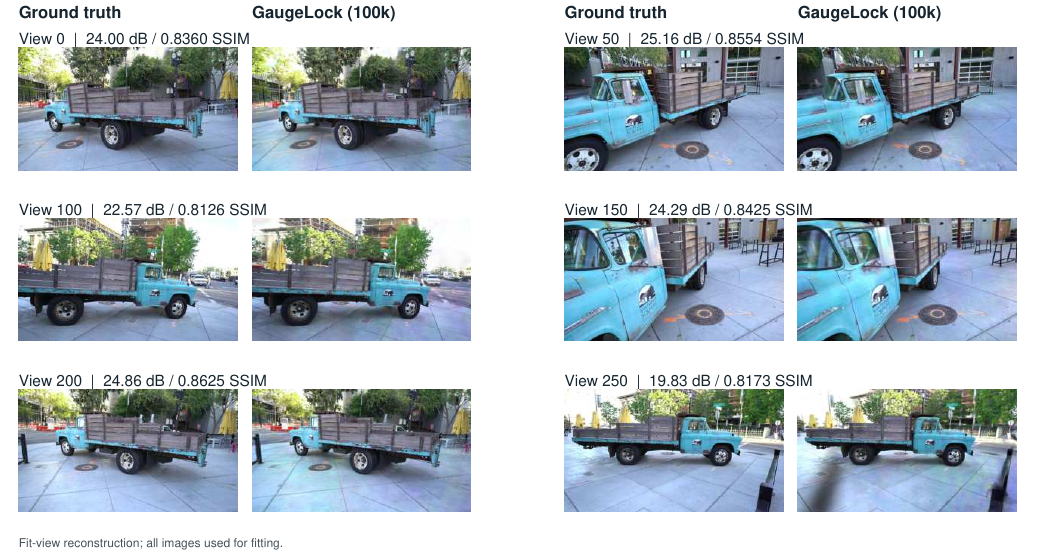}
\captionof{figure}{\textbf{Truck: all six saved 100k contact views.} These full-field reference/render pairs are fitted-view reconstruction examples from an accepted run. Scores are stored per-view PSNR/SSIM, with no held-out NVS claim.}
\label{fig:tnt-gallery-truck}
\end{minipage}
\par\medskip

\clearpage

\subsection{Tanks and Temples contact gallery: Barn and Ignatius}

\label{app:tnt-gallery-2}

\par\smallskip
\noindent\begin{minipage}{\textwidth}
\centering
\includegraphics[width=0.98\textwidth]{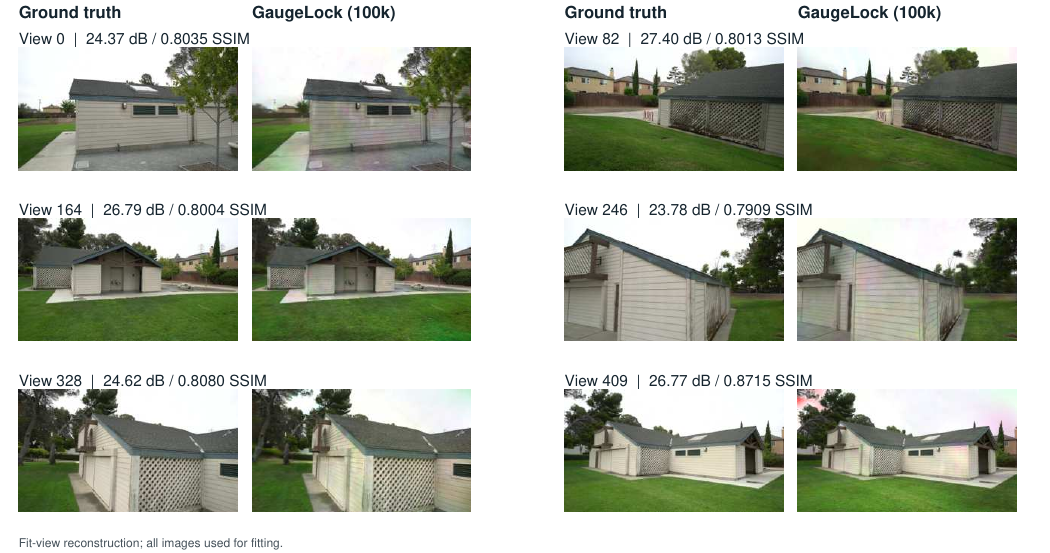}
\captionof{figure}{\textbf{Barn: all six saved 100k contact views.} These full-field reference/render pairs are fitted-view reconstruction examples from an accepted run. Scores are stored per-view PSNR/SSIM, with no held-out NVS claim.}
\label{fig:tnt-gallery-barn}
\end{minipage}
\par\medskip

\par\smallskip
\noindent\begin{minipage}{\textwidth}
\centering
\includegraphics[width=0.98\textwidth]{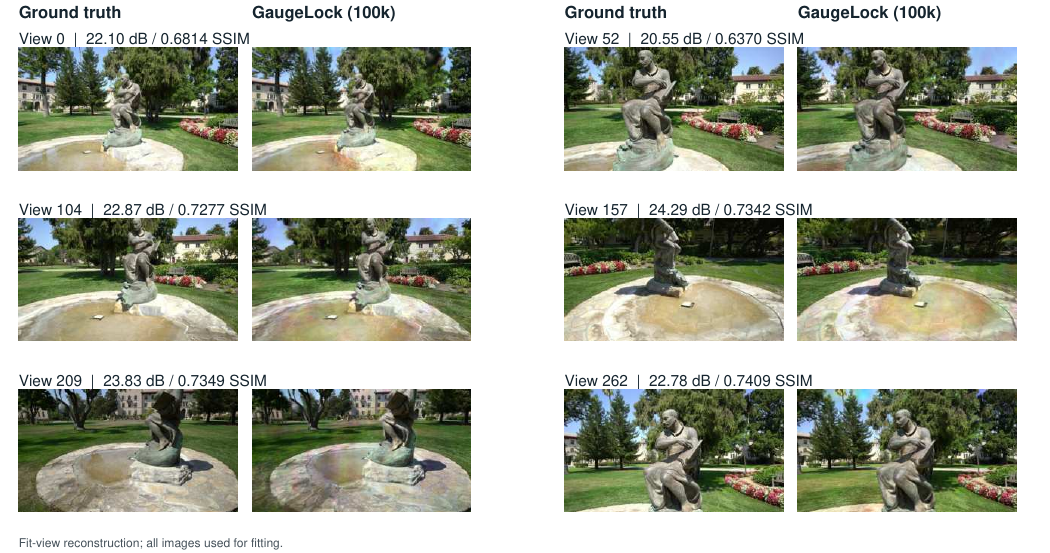}
\captionof{figure}{\textbf{Ignatius: all six saved 100k contact views.} These full-field reference/render pairs are fitted-view reconstruction examples from an accepted run. Scores are stored per-view PSNR/SSIM, with no held-out NVS claim.}
\label{fig:tnt-gallery-ignatius}
\end{minipage}
\par\medskip

\clearpage

\subsection{Failed-validation diagnostic: Courthouse}

\label{app:courthouse-gallery}

Courthouse completed image optimization but failed the predeclared background-densification validator. Its 199 topology events produced zero clones and zero splits; the free population remained at its 62,493-point initialization. The all-1,106-view reconstruction scores are 19.7209~dB PSNR and 0.7777 SSIM. They remain outside the accepted-scene aggregates.

\par\smallskip
\noindent\begin{minipage}{\textwidth}
\centering
\includegraphics[width=0.98\textwidth]{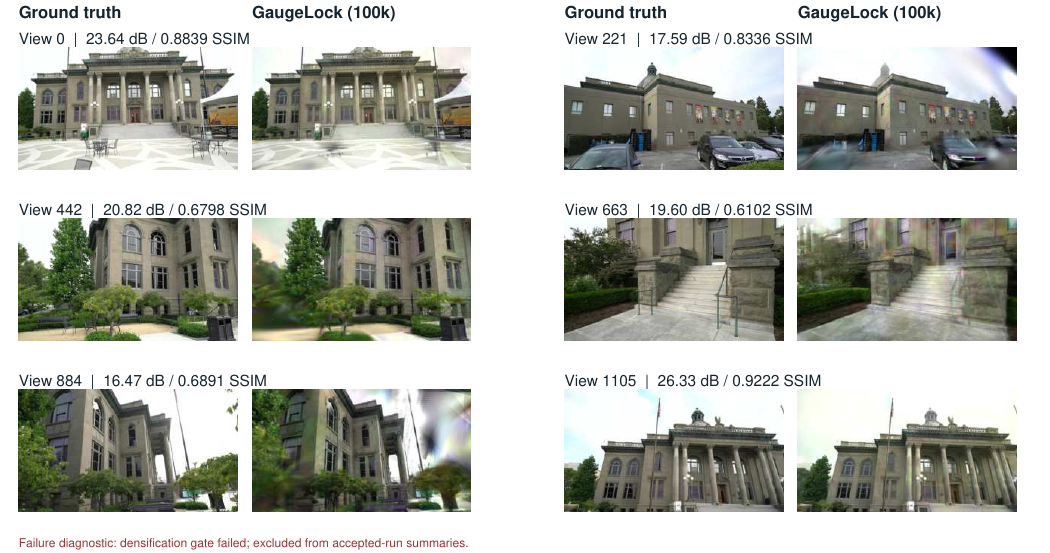}
\captionof{figure}{\textbf{Courthouse: all six saved contacts from the failed-validation run.} The same reference/render layout and full RGB field of view are retained. These are fitted images, with their archived per-view scores. The figure documents a protocol-validation failure and is not an additional accepted benchmark endpoint.}
\label{fig:tnt-gallery-courthouse}
\end{minipage}
\par\medskip

The paired images expose visible reconstruction limitations while preserving the original reference image boundaries. A completed iteration counter alone does not establish that the intended mixed-population training recipe executed. This diagnostic therefore complements the accepted scenes without changing their means or the reported cohort.

\clearpage
\subsection{Preserved indoor geometry: Room and Counter}
\label{app:mip-indoor-geometry}
The saved Room and Counter clouds contain 1,836,011 and 1,919,265 fixed anchors, respectively. Figure~\ref{fig:mip-indoor-geometry} complements their image galleries with spatial views of those actual clouds. The full views include distant support; the complementary detail viewports expose indoor structure at a larger display scale.

\par\medskip
\noindent\begin{minipage}{\textwidth}
\centering
\includegraphics[width=\textwidth]{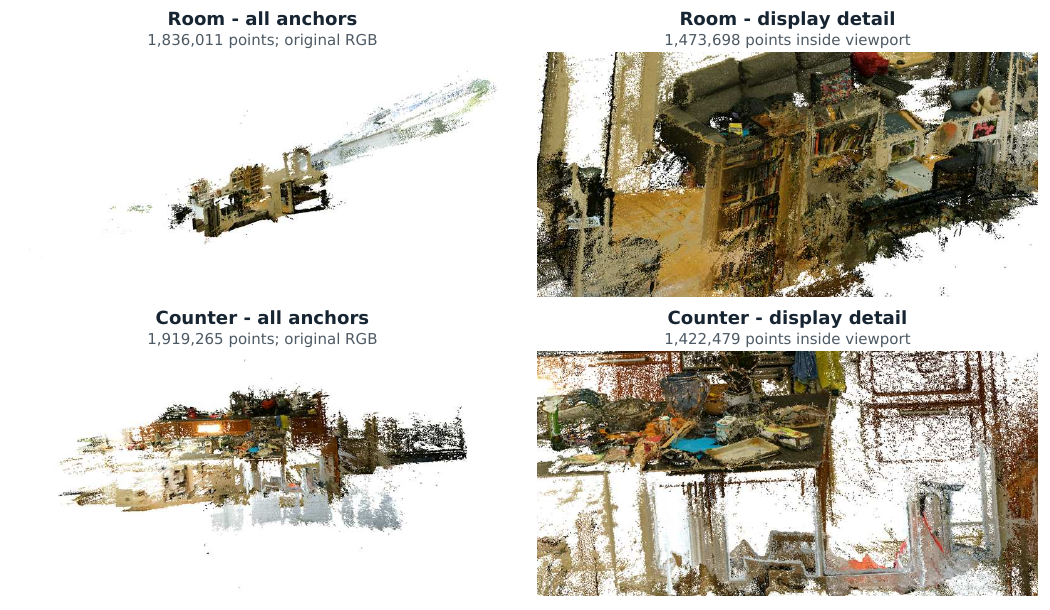}
\captionof{figure}{\textbf{Room and Counter fixed-anchor point clouds.} Rows show the two scenes; columns show a full orthographic view and an explicitly labeled detail viewport. All source coordinates and RGB are retained. Every point is submitted for rendering; ordinary depth occlusion applies, and the detail viewport clips points outside its field of view. These are transductive COLMAP-derived anchor clouds, not meshes or renderings of the learned free-background population.}
\label{fig:mip-indoor-geometry}
\end{minipage}

\par\medskip
\paragraph{Display protocol.}
The source files are the archived \texttt{trusted\_anchors\_fixed.ply} exports. Camera orientations and viewport scales are chosen for spatial inspection and are independent of the fitted and held-out RGB cameras. The full views frame all projected source points without percentile clipping. Detail viewport settings and the numbers of source points inside each viewport are recorded with the figures. No point removal, coordinate adjustment, color enhancement, surface completion, or new ground-truth scoring is applied.

\paragraph{Interpretation.}
The paired photographs and point clouds answer different questions. Image reconstruction includes both the fixed anchors and the learned free population, whereas these point clouds show only the preserved anchor subset. A visually plausible RGB image therefore does not establish complete retained geometric support. Conversely, a missing region in this anchor display does not imply that every pixel covering that region is absent from the mixed-population RGB rendering.

\clearpage
\subsection{Preserved outdoor geometry across Mip-NeRF 360}
\label{app:mip-outdoor-geometry}
Figure~\ref{fig:mip-outdoor-geometry} extends the geometry coverage to Garden, Bicycle, Stump, Treehill, and Flowers. The point counts are 2,175,308; 2,188,043; 2,013,595; 1,303,265; and 2,073,086, respectively. These are counts of the saved fixed subset and exclude each run's separate free population.

\par\medskip
\noindent\begin{minipage}{\textwidth}
\centering
\includegraphics[width=\textwidth]{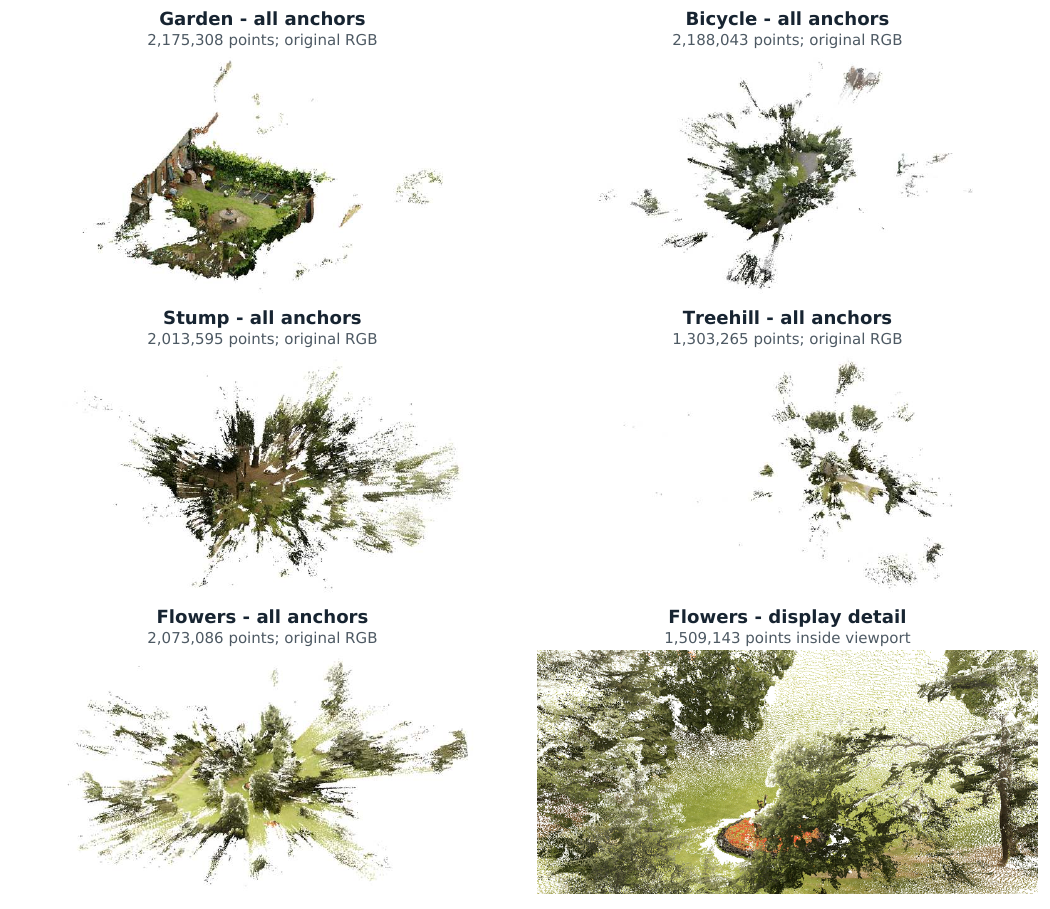}
\captionof{figure}{\textbf{Outdoor fixed-anchor geometry.} The top two rows show full views of Garden/Bicycle and Stump/Treehill. The final row shows Flowers in full and in a labeled detail viewport. Full views retain all projected points in the viewport; ordinary occlusion remains. Sparse distant support and gaps are preserved. The original point coordinates and RGB are unchanged, and display scale is chosen independently for each scene. No common metric scale or new geometric accuracy ordering is implied.}
\label{fig:mip-outdoor-geometry}
\end{minipage}

\clearpage
\subsection{Preserved Tanks and Temples anchor geometry}
\label{app:tnt-anchor-geometry}
Meetingroom, Truck, and Ignatius provide saved clouds with 2,099,532; 2,077,755; and 2,108,741 fixed anchors, respectively. Figure~\ref{fig:tnt-anchor-geometry} displays those clouds in their archived coordinate frames. It does not apply the public-ground-truth evaluator's alignment or crop and does not recompute its distances.

\par\medskip
\noindent\begin{minipage}{\textwidth}
\centering
\includegraphics[width=\textwidth]{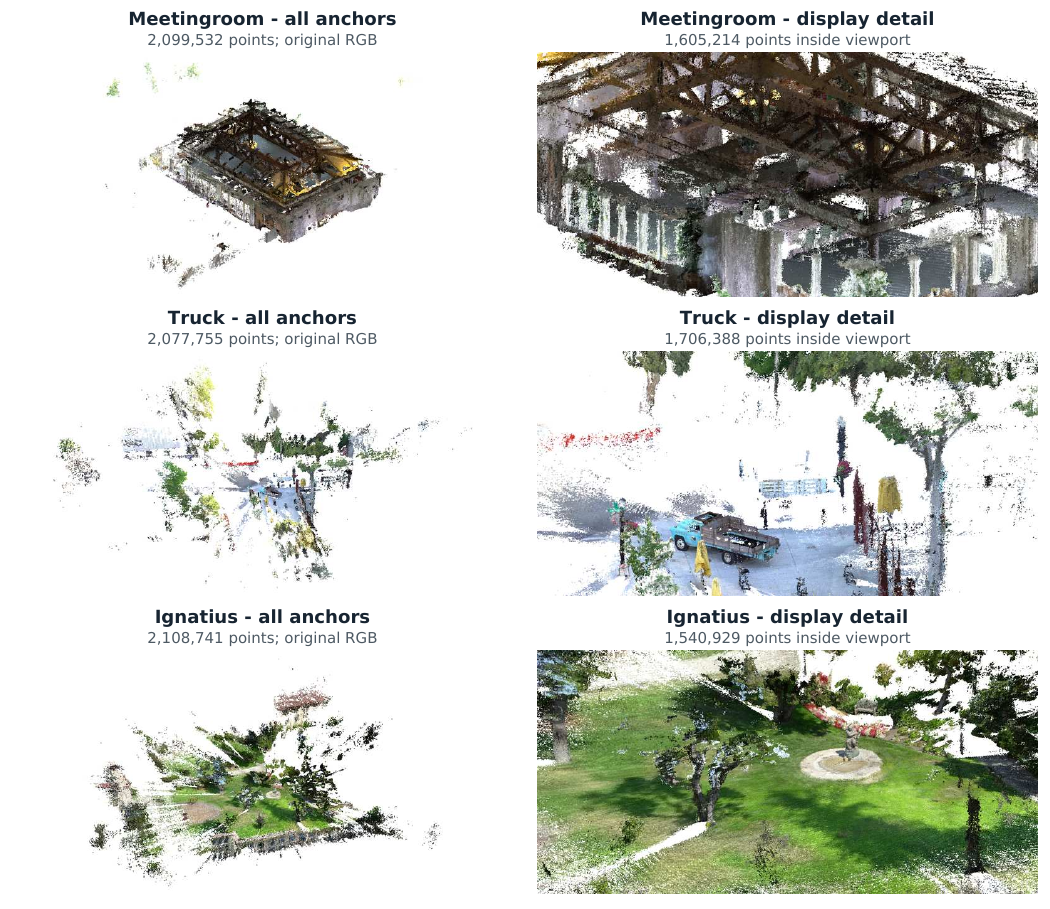}
\captionof{figure}{\textbf{Meetingroom, Truck, and Ignatius fixed-anchor clouds.} Each row shows one full view and one explicitly labeled detail viewport, using the original source RGB. All source points are submitted for rendering; viewport clipping in the details is recorded separately from occlusion. These MonoMVSNet-derived fixed anchors exclude the learned free background. Their original colors are not evaluator error colors. The reported precision/recall/F-scores remain the separately aligned and cropped evaluations in Table~\ref{tab:tntgeometry}.}
\label{fig:tnt-anchor-geometry}
\end{minipage}

\par\smallskip
Barn's accepted RGB reconstruction remains in the contact gallery. Its archived outputs do not include the fixed-anchor PLY, so Barn has no geometry panel. The omission does not change Barn's evaluation scores.

\clearpage
\subsection{Additional indoor surfaces reconstructed from anchors}
\label{app:additional-anchor-meshes}
We complement the saved RGB and point clouds with explicit triangle meshes for Room, Counter, and Truck. Each uses a documented spatial crop of the preserved fixed anchors. Further outdoor and TnT scenes appear in Appendix~\ref{app:more-anchor-meshes}. These are qualitative reconstructions of existing support; they do not extract the learned rendering depths or measure improvement from photometric training.

\par\smallskip
\noindent\begin{minipage}{\textwidth}
\centering
\includegraphics[width=\textwidth]{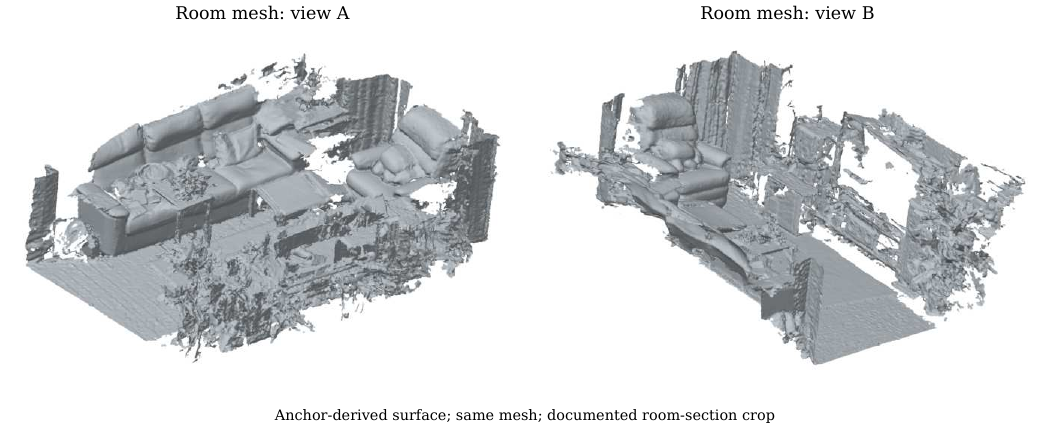}
\captionof{figure}{\textbf{Room: a surface from the saved indoor anchor crop.} Two orientations of the same mesh show the sofa, chair, piano, and nearby floor. The crop contains 1,009,415 original anchor points. Neutral shading exposes surface support and remaining gaps; the earlier full-cloud display is retained in Fig.~\ref{fig:mip-indoor-geometry}.}
\label{fig:room-anchor-mesh}
\end{minipage}

\par\medskip
\noindent\begin{minipage}{\textwidth}
\centering
\includegraphics[width=\textwidth]{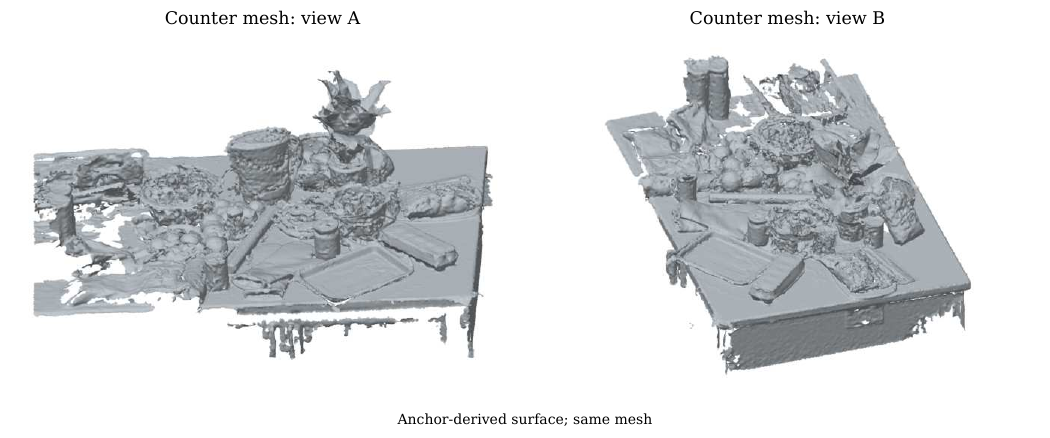}
\captionof{figure}{\textbf{Counter: a surface from the tabletop and objects.} Two orientations show one mesh reconstructed from 935,285 unchanged crop points. The mesh includes the tabletop, bowls, cups, and nearby objects. Both indoor crops use full-scene COLMAP anchors and exclude the separate free Gaussian population. The recipe and mesh counts appear in Table~\ref{tab:additional-anchor-meshes}.}
\label{fig:counter-anchor-mesh}
\end{minipage}

\clearpage
\subsection{Truck surface and reproducible mesh protocol}
\label{app:additional-mesh-protocol}
\noindent\begin{minipage}{\textwidth}
\centering
\includegraphics[width=\textwidth]{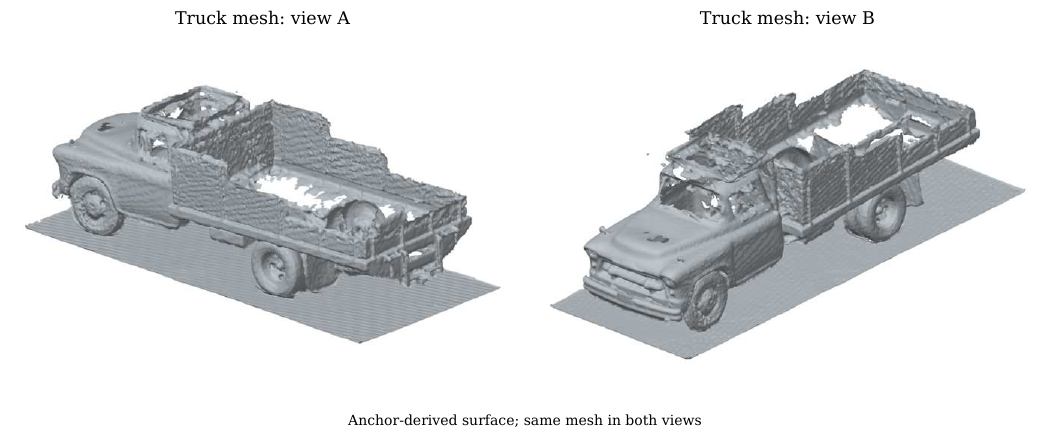}
\captionof{figure}{\textbf{Truck: a surface from the saved MVS anchors.} Two views of the same cab, bed, wheels, and immediate-ground crop. Missing support and surface ripples remain visible. This mesh uses 304,321 of the 2,077,755 saved anchors. The precision/recall/F-score in Table~\ref{tab:tntgeometry} evaluates the separately aligned anchor cloud, not this reconstructed mesh.}
\label{fig:truck-anchor-mesh}
\end{minipage}

\par\medskip
\noindent\begin{minipage}{\textwidth}
\centering
\captionof{table}{\textbf{Additional qualitative mesh artifacts.} Counts describe the exported triangle meshes, not accuracy. The support threshold is three times each scene's archived anchor-preparation voxel size, in its own model units. It is neither a shared physical scale nor an evaluation threshold.}
\label{tab:additional-anchor-meshes}
\small
\begin{tabular}{lrrrr}
\toprule
Scene & Crop points & Mesh vertices & Triangles & Support threshold \\
\midrule
Room & 1,009,415 & 643,917 & 1,235,143 & 0.040059 \\
Counter & 935,285 & 555,081 & 1,078,266 & 0.028697 \\
Truck & 304,321 & 367,814 & 727,376 & 0.042505 \\
\bottomrule
\end{tabular}

\end{minipage}

\paragraph{Reconstruction.}
A fixed box in a recorded orthonormal frame selects each crop by visual inspection. All selected source positions are retained without further downsampling. We normalize the supplied normals and orient them with consistent tangent-plane neighborhoods ($k=30$), then use Open3D 0.19 Poisson reconstruction (depth~9, scale~1.05, four threads). Vertices below the first density percentile or farther than the scene's support threshold from the input crop are removed, followed by duplicate, degenerate-triangle, and unreferenced-vertex cleanup. The output includes no additional smoothing, decimation, manual hole filling, or connected-component selection.

\paragraph{Display and interpretation.}
Each pair renders the same saved mesh with a uniform neutral material, fixed camera-space lighting, and complementary orthographic cameras that frame every vertex. The camera choice is independent of the RGB evaluation views. Poisson reconstruction can interpolate and extrapolate a surface; support trimming limits unsupported regions but does not establish geometric accuracy or watertightness. The main DTU comparisons continue to use their evaluated rendered-depth TSDF meshes. Exact crops, settings, source hashes, reconstruction records, and camera settings accompany these qualitative additions; the separate mesh bundle supplies the cropped point clouds and triangle PLYs.

\clearpage
\subsection{Additional outdoor surfaces: Garden and Stump}
\label{app:more-anchor-meshes}
Figures~\ref{fig:garden-mesh-v15} and~\ref{fig:stump-mesh-v15} extend the anchor-derived surfaces to two outdoor Mip-NeRF 360 scenes. Each pair shows a single mesh from a documented spatial crop, alongside the full-cloud context already retained in Fig.~\ref{fig:mip-outdoor-geometry}. The geometry remains full-scene COLMAP support; these meshes do not extract the learned rendering depths.

\par\medskip
\noindent\begin{minipage}{\textwidth}
\centering
\includegraphics[width=\textwidth]{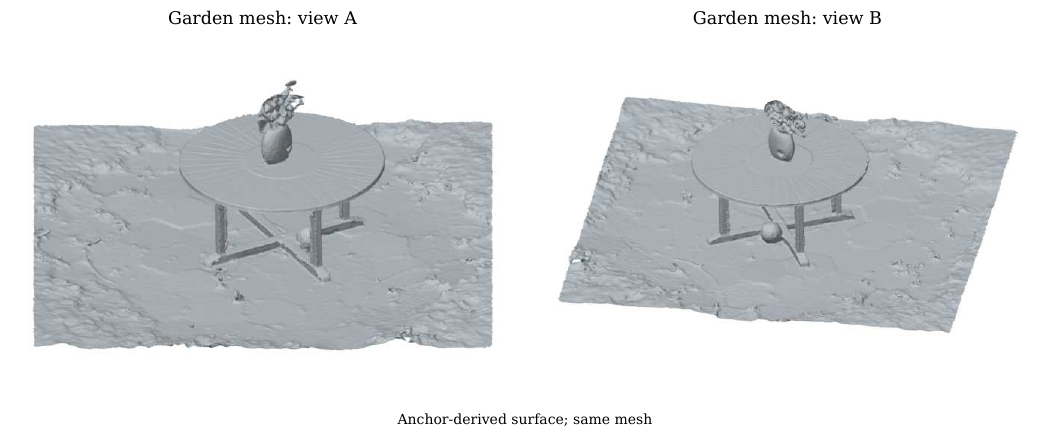}
\captionof{figure}{\textbf{Garden: two views of the same anchor-derived surface.} The crop includes the round table, its centerpiece and legs, and nearby paving. The saved artifacts contain 502,559 original crop points; 459,608 mesh vertices and 913,893 triangles.}
\label{fig:garden-mesh-v15}
\end{minipage}

\par\medskip
\noindent\begin{minipage}{\textwidth}
\centering
\includegraphics[width=\textwidth]{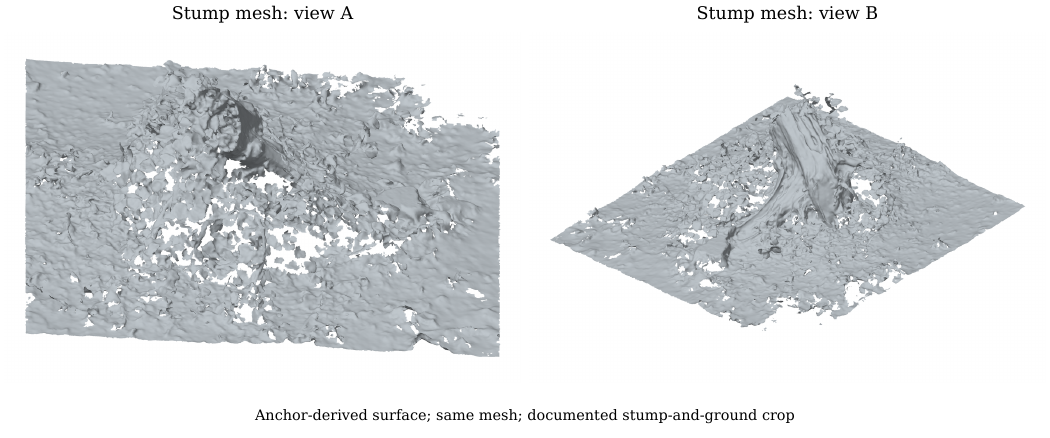}
\captionof{figure}{\textbf{Stump: two views of the same anchor-derived surface.} The crop includes the central stump, bark, and immediate ground with nearby vegetation. The saved artifacts contain 983,142 original crop points; 539,902 mesh vertices and 1,025,923 triangles. Incomplete foliage and ground support remain visible. Stump's archive records no preparation downsampling; its stored voxel parameter is used only to set the reconstruction support threshold.}
\label{fig:stump-mesh-v15}
\end{minipage}

\clearpage
\subsection{Additional Tanks and Temples surfaces}
\label{app:more-tnt-meshes}
Figures~\ref{fig:ignatius-mesh-v15} and~\ref{fig:meetingroom-mesh-v15} add complementary TnT geometry to the Truck mesh. Both reconstruct the fixed MonoMVSNet anchor subset and exclude the learned free background. Crops are selected for spatial inspection without optimizing against ground-truth geometry.

\par\medskip
\noindent\begin{minipage}{\textwidth}
\centering
\includegraphics[width=\textwidth]{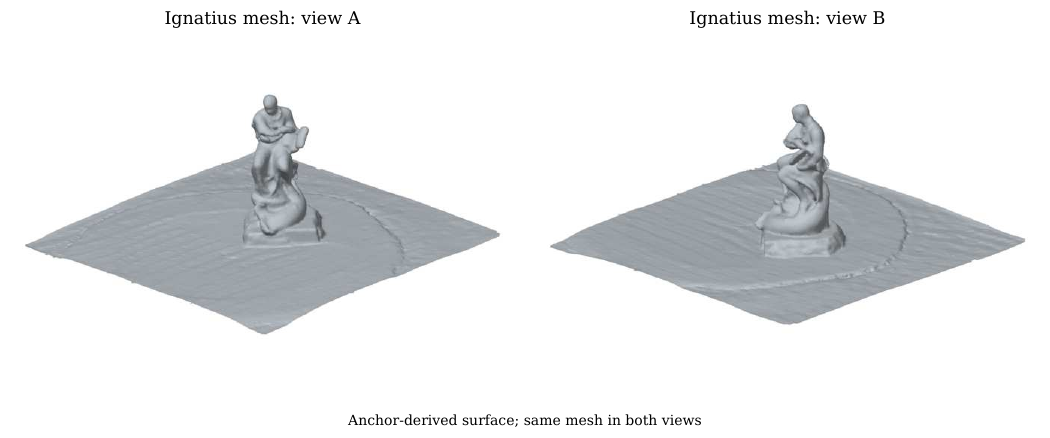}
\captionof{figure}{\textbf{Ignatius: two views of the same anchor-derived surface.} The crop includes the statue, pedestal, and nearby ground. The saved artifacts contain 45,360 original crop points; 90,973 mesh vertices and 181,363 triangles. The reported TnT precision/recall/F-score evaluates the separately aligned anchor cloud, not this mesh.}
\label{fig:ignatius-mesh-v15}
\end{minipage}

\par\medskip
\noindent\begin{minipage}{\textwidth}
\centering
\includegraphics[width=\textwidth]{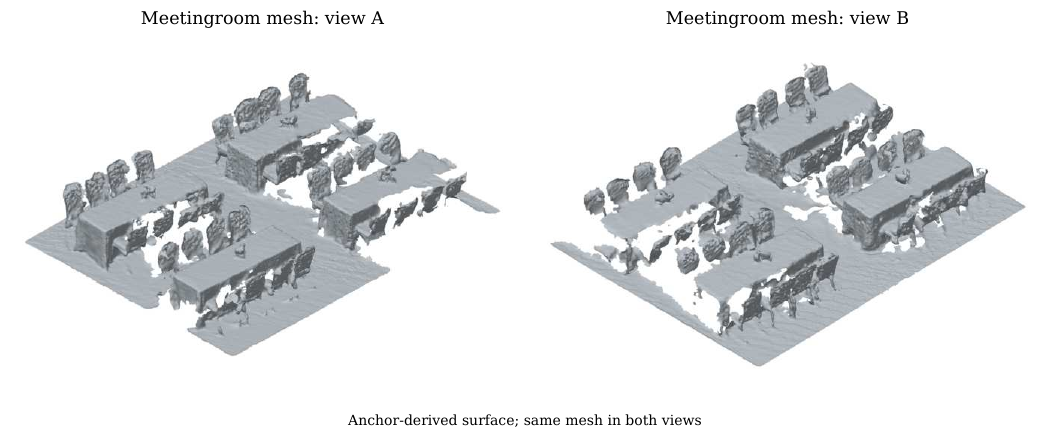}
\captionof{figure}{\textbf{Meetingroom: two views of the same anchor-derived surface.} The crop includes the meeting tables, chairs, and immediate floor. The saved artifacts contain 156,548 original crop points; 362,227 mesh vertices and 715,989 triangles. Thin structures and incomplete surface support remain visible; no manual completion is applied.}
\label{fig:meetingroom-mesh-v15}
\end{minipage}

\par\smallskip
\noindent\textbf{Shared reconstruction and display.} These four additions use the protocol in Appendix~\ref{app:additional-mesh-protocol}: normal orientation ($k=30$), Poisson depth~9 and scale~1.05, and removal of low-density or unsupported vertices. Support distance is three times the archived preparation scale parameter, in each scene's own model units. No additional input downsampling, surface smoothing, decimation, manual hole filling, or component selection is applied. Exact crops, thresholds, counts, hashes, and camera settings are recorded with the saved meshes.

\end{document}